\documentclass{article}

\PassOptionsToPackage{numbers, compress}{natbib}
\usepackage[preprint]{conference}

\usepackage[utf8]{inputenc}
\usepackage[T1]{fontenc}
\usepackage{hyperref}
\usepackage{url}
\usepackage{booktabs}
\usepackage{amsfonts}
\usepackage{microtype}
\usepackage{xcolor}

\usepackage{amsmath}
\usepackage{multirow}
\usepackage{graphicx}
\usepackage{wrapfig}
\usepackage{xspace}
\usepackage{needspace}
\usepackage{colortbl}
\usepackage{caption}

\usepackage{tcolorbox}
\tcbuselibrary{skins}

\newcommand{\algname}{ANCHOR\xspace}

\definecolor{absgray}{RGB}{242,243,245}
\definecolor{metablue}{RGB}{0,102,204}

\hypersetup{colorlinks,linkcolor={blue},citecolor={blue},urlcolor={metablue}}

\title{Calibrating Answer Preferences with Evidence-Aware Rewards\\in Video Retrieval-Augmented Generation}

\begin{document}

\newcommand{\customabstractpage}{
\begin{tcolorbox}[
    enhanced,
    colback=absgray,
    colframe=absgray,
    boxrule=0pt,
    arc=8pt,
    left=3mm,
    right=3mm,
    top=3mm,
    bottom=3mm
]

{\Large\bfseries
Calibrating Answer Preferences with Evidence-Aware Rewards
in Video Retrieval-Augmented Generation
\par}

\vspace{3mm}

Jisu Shin$^{1,*}$, Yuho Lee$^{1,*}$, Taewon Yun$^{1}$, Seunghwan Bang$^{1}$, Hwanjun Song$^{1}$\par

\vspace{1mm}

$^{1}$KAIST \quad $^{*}$Equal contribution\par

\vspace{1mm}

\vspace{4mm}

\noindent
Video retrieval-augmented generation (Video-RAG) enables multimodal large language models to answer questions about long videos using retrieved segments. Existing studies largely focus on retrieval. Yet generation remains challenging even when the ground-truth evidence is retrieved, as visually similar distractors from the same video inevitably come with it. In a controlled Video-RAG setup that always includes the evidence and varies only the number of distractors, single-pass accuracy declines as more chunks are retrieved, while sampling several responses often recovers the correct answer. The correct answer is thus often among the generator's candidates but is not the one it prefers. We propose ANCHOR, an evidence-grounded preference calibration framework that ranks the candidates sampled for the same input by outcome-level correctness and by their grounding in the annotated evidence, and reinforces the higher-ranked ones. On two backbones, ANCHOR consistently  improves accuracy under distractors without extra inference cost, and its gains extend to an out-of-distribution benchmark and to agentic Video-RAG pipelines.

\vspace{4mm}

\noindent
\begin{minipage}[t]{0.65\textwidth}
{\small
\textbf{Date:} December 2, 2026\par
\textbf{Correspondence:} Hwanjun Song
({\color{metablue}\href{mailto:songhwanjun@kaist.ac.kr}{songhwanjun@kaist.ac.kr}})\par
\textbf{First Authors (equal contribution):}\par
Jisu Shin ({\color{metablue}\href{mailto:jisu3389@kaist.ac.kr}{jisu3389@kaist.ac.kr}})\par
Yuho Lee ({\color{metablue}\href{mailto:yuholee@kaist.ac.kr}{yuholee@kaist.ac.kr}})\par

}
\end{minipage}
\hfill
\begin{minipage}[t]{0.23\textwidth}
\vspace*{-0.1cm}
\raggedleft
\includegraphics[width=1.0\linewidth]{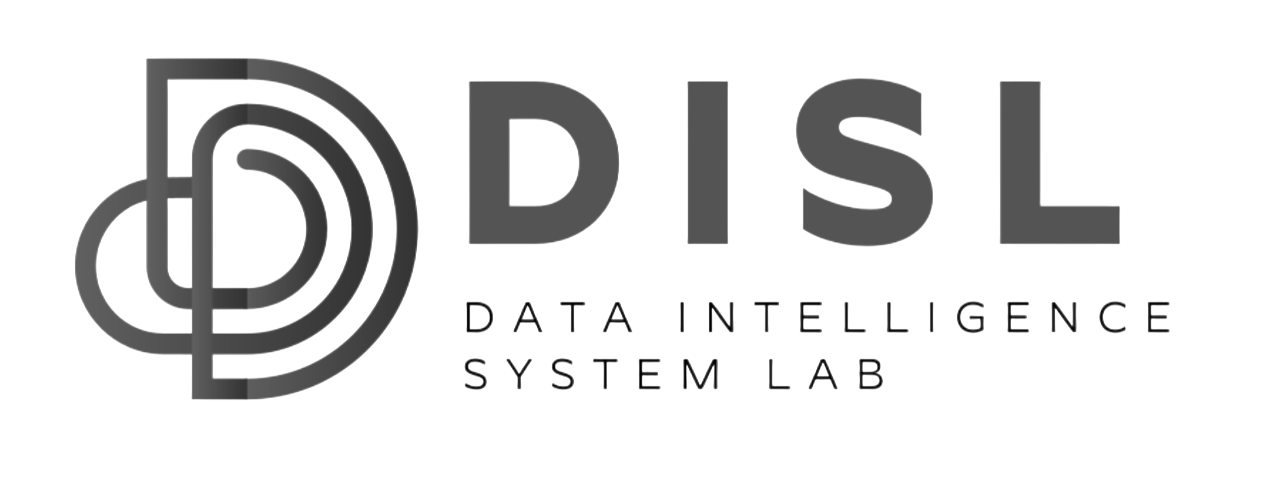}
\end{minipage}

\end{tcolorbox}
}

\thispagestyle{empty}

\vspace*{-1.3cm}

\customabstractpage
\suppressfloats[t]

\section{Introduction} \label{main:intro}

As real-world videos, from egocentric lifelogs to broadcast archives, increasingly extend over hours or even days, processing entire recordings with multimodal large language models (MLLMs) is impractical due to context window limitations and computational costs \cite{yang2025egolife, chen2025cg, wang2024videoagent}. Video retrieval-augmented generation (Video-RAG) has thus emerged as a standard way to long-video understanding, retrieving query-relevant segments and providing them as context to a generator \cite{luo2026video, lee2026rethinking, yeo2026worldmm}. Of its two stages, retrieval is widely regarded as the main bottleneck, and most prior work improves what is retrieved via stronger retrievers \cite{lee2026rethinking, xue2025adavideorag}, richer indexing \cite{luo2026video, xue2025adavideorag}, and agentic search \cite{yin2026hierarchical, yeo2026worldmm}. 

\begin{figure}[t]
    \centering
    \includegraphics[width=\textwidth]{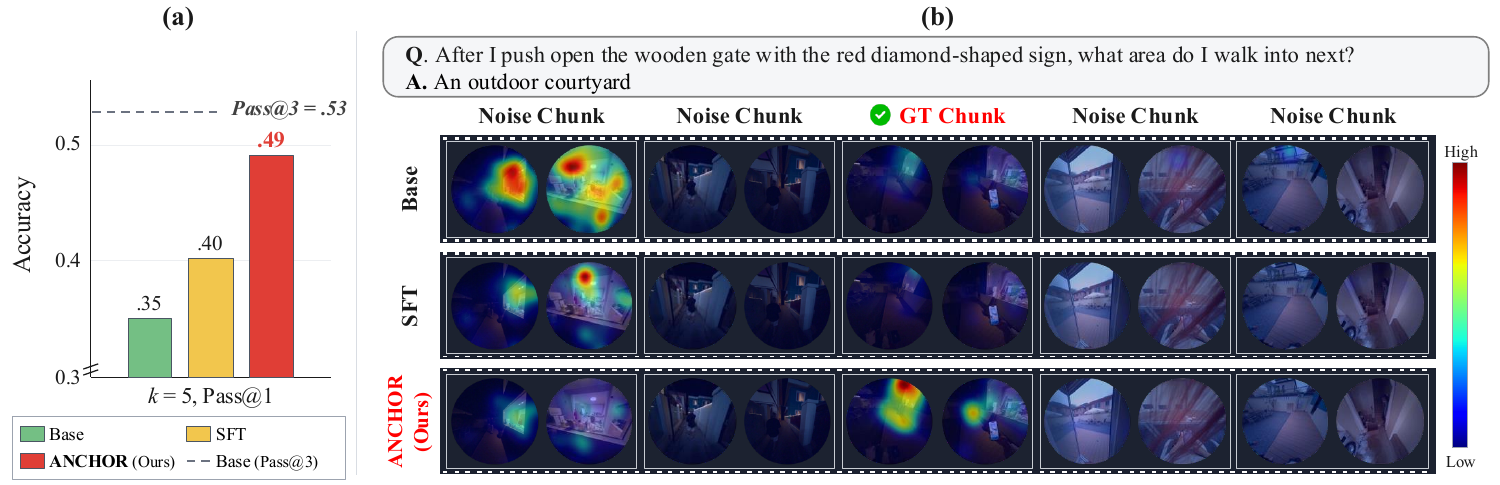}
    \vspace*{-0.5cm}
    \caption{Preference calibration with evidence grounding in Video-RAG. (a) Calibration matters. On V-RAGBench with the top-$k$ retrieved chunks as input ($k{=}5$), the base generator is correct far more often within three samples (Pass@$3$, temperature 1.0) than in a single pass (Pass@$1$), and \algname{} closes most of this gap in a single pass. (b) Evidence grounding. Visual attention over the five retrieved chunks during answer generation, where \algname{} attends to the GT chunk rather than to the visually similar noise chunks.}
    \label{fig:teaser}
\end{figure}

In contrast, the generation stage has received far \emph{less} attention, yet it is equally decisive, as a retrieved segment helps only if the generator actually uses it. Even when the ground-truth evidence is retrieved, it never arrives alone. The other top-ranked segments are, by construction, those most similar to the query \cite{cuconasu2024power, song2026aligning}, and in Video-RAG they come from the same video, sharing its people, objects, and scenes. These \emph{intra}-video distractors resemble the evidence in appearance, and often differ mainly in the action or timing that the answer depends on. Each also adds thousands of visual tokens, turning the evidence into a needle in a haystack \cite{wang2025multimodal, liu2024lost}. The problem worsens as the top-$k$ is raised, which improves recall but also admits more distractors, making it harder for the generator to single out the true evidence among visually similar segments \cite{song2026aligning}.

While the robustness of generators to distractors has been actively studied in text-based RAG, it has largely been treated as a matter of \emph{noise} that can be filtered out before generation \cite{xu2024recomp, cuconasu2024power} or ignored through fine-tuning on distractor-augmented inputs \cite{song2026aligning, ren2026context}. Such methods can draw on lexical or topical cues that often separate a distracting passage from the evidence, whereas an intra-video distractor shows the same scene and entities that the query describes and often supports a plausible answer of its own. A substantial part of the failure may therefore lie not in producing the answer but in preferring it among \emph{plausible} candidates. Indeed, Pass@$3$ is well above Pass@$1$ (Fig. \ref{fig:teaser}(a)), so the correct answer is often already within the generator’s output distribution, yet it is not the one the generator favors. What such cases require is not a new capability but \emph{preference calibration}, which makes the more appropriate responses among the generator’s sampled candidates more likely \cite{chen2024preference, thies2026calibrated}, and we accordingly view it as a key part of the generation bottleneck in Video-RAG.

Building on this view, we propose \algname{} (\textbf{A}ligning \textbf{N}oisy \textbf{C}andidates via \textbf{H}ybrid \textbf{O}utcome and \textbf{R}eference attention), an evidence-grounded preference calibration framework that uses an \emph{anchor}, a frozen copy of the generator taken before training, to identify which candidates to reinforce. The anchor does not generate an answer. Instead, each candidate is fed to it as the response to the query and the retrieved video, and the share of the attention from the candidate to the video that falls on the annotated evidence rather than on the distractors indicates how strongly the candidate is grounded in the evidence. \algname{} combines this \emph{anchor-based grounding} with outcome-level correctness to rank the candidates sampled for the same input, so that those that are both correct and grounded rank highest. As calibration is carried out through policy optimization, the ranking serves as the reward, and the candidates ranked above the rest of their group become more likely. Because the anchor is a \emph{frozen} copy of the generator itself, the ranking needs no external grounding model and keeps the same standard throughout training, so the generator can raise its reward only by changing what it generates. As a result, the generator more often gives the correct answer in a single pass, as seen in Fig. \ref{fig:teaser}(a), and attends to the evidence rather than to the distractors, as seen in Fig. \ref{fig:teaser}(b).

In our experiments, we train \algname{} on V-RAGBench \cite{lee2026rethinking} with two backbones, Qwen3-VL-4B and Gemma-4-E4B, and evaluate it both on V-RAGBench, where the evidence is always included among a varying number of intra-video distractors, and on CG-Bench \cite{chen2025cg} as an out-of-distribution test with end-to-end retrieval. We compare it with four methods for robust RAG generation and standard SFT on the same backbones, and with five frontier MLLMs evaluated off the shelf. Beyond accuracy, we examine whether the trained generators attend to the evidence, compare the anchor with judge-based grounding signals, and use \algname{} as the generator of agentic Video-RAG pipelines. Our contributions are summarized as follows.
\begin{itemize}
    \item We show that Video-RAG generation degrades under intra-video distractors even when the evidence is retrieved, and that much of this failure is one of preference calibration, as the correct answer is often among the generator’s candidates but is not the one it prefers.
    \item We propose \algname{}, which calibrates the generator by ranking its own candidates with outcome-level correctness and evidence grounding measured by a frozen anchor, and by reinforcing the higher-ranked ones.
    \item \algname{} improves accuracy under distractors by 12.6 and 10.1 points on two 4B-scale backbones, outperforms all baselines on the same backbones, and extends to an out-of-distribution benchmark and agentic Video-RAG pipelines at no additional inference cost.
\end{itemize}

\section{Related Work} \label{sec:related}

\begin{figure}[t]
    \centering
    \includegraphics[width=\textwidth]{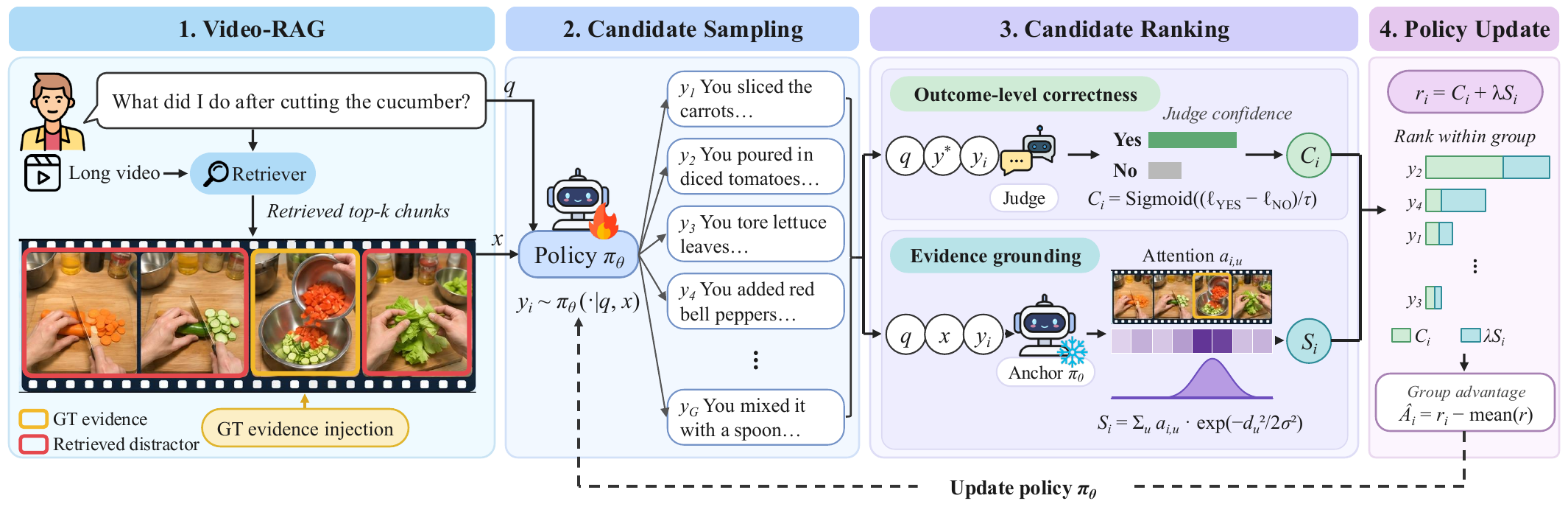}
    \caption{Overview of \algname{}. (1) For each training query, the ground-truth evidence is injected among top-ranked distractor chunks of the same video; (2) The policy $\pi_\theta$ samples a group of candidate responses; (3) Each candidate is scored for outcome-level correctness ($C_i$) by a frozen judge and for evidence grounding ($S_i$) by the anchor ($\pi_0$), a frozen copy of the generator whose attention shows how much the candidate relies on the evidence; and (4) The combined reward ($r_i$) is compared within the group, and candidates above the group mean are reinforced. The judge and the anchor are used only during training.}
    \label{fig:overview}
\end{figure}

\textbf{Long-Video Understanding.}
Previous studies on scaling MLLMs from short clips to hour-long videos have largely focused on managing the volume of visual tokens \cite{li2024llama, shen2024longvu}. Input-level methods reduce the visual input directly by pruning redundant spatial tokens, merging adjacent frames, or selecting query-relevant keyframes \cite{li2024llama, tang2025adaptive}. Another line of work builds hierarchical memory banks or converts video intervals into dense text captions so that an LLM can reason over long horizons without holding raw frames in memory \cite{song2024moviechat, he2024ma, zhang2024simple}. While both directions scale temporal coverage, aggressive visual compression and caption bottlenecks can lose fine-grained spatial or temporal cues needed for precise question answering \cite{fu2025video, chen2025cg}. Video-RAG avoids this information loss by indexing video chunks and feeding raw frames only from segments relevant to a given query \cite{luo2026video, jeong2025videorag, lee2026rethinking}. Within this paradigm, recent works design multimodal retrievers \cite{lee2026rethinking, xue2025adavideorag}, build structured scene graphs or multi-granular indexes \cite{luo2026video, xue2025adavideorag}, and employ iterative search agents to boost retrieval recall \cite{wang2024videoagent, yeo2026worldmm, yin2026hierarchical}. However, these systems improve only what the generator receives and leave the generator itself unchanged, so nothing leads it to prefer the answer grounded in the evidence over those suggested by look-alike segments.

\smallskip\smallskip\noindent
\textbf{Robust Generation in RAG.}
Retrieval-augmented generation (RAG) retrieves top-ranked segments with high similarity to a query and provides them as context to a generator \cite{lewis2020retrieval}. By construction, however, similarity-based retrieval inevitably introduces hard negatives alongside the ground-truth evidence \cite{cuconasu2024power, jin2025long}. In text-based RAG, prior studies show that such retrieved distractors and their positions degrade answer generation even when the ground-truth passage is present \cite{liu2024lost, cuconasu2024power, amiraz2025distracting}. Treating these distractors primarily as external noise, existing text-RAG methods mitigate them by reordering or filtering retrieved passages prior to generation \cite{jin2025long, xu2024recomp}, training models to critique retrieved contexts \cite{asai2024selfrag, yan2026corrective}, or fine-tuning generators on distractor-augmented inputs \cite{zhang2024raft, yoran2024making, song2026aligning, ren2026context}. Extending robust generation to Video-RAG, however, presents distinct challenges. Unlike separate text documents that can often be distinguished by lexical or topical cues, intra-video distractors come from the same recording, sharing recurring scenes, people, and objects with the true evidence while often supporting plausible answers of their own \cite{lee2026rethinking}. Moreover, each video segment spans thousands of visual tokens across multiple frames, heavily diluting the decisive evidence within the context \cite{wang2025multimodal, liu2024lost}. Despite the challenges, how to calibrate a Video-RAG generator to favor evidence-grounded answers amidst visually similar intra-video distractors remains unexplored.

\section{ANCHOR Method}
\label{sec:method}

We propose \algname{}, which calibrates a generator so that, among the responses it can produce for an input, those that are correct and grounded in the evidence become the most likely. It ranks the candidates sampled for each input by a criterion and reinforces the higher-ranked ones through policy optimization, so the difficulty lies in the criterion. Neither an outcome-level check nor a judge that grades the response reliably tells whether an answer is tied to the evidence, as look-alike distractors yield similar responses. \algname{} therefore ranks candidates by \emph{where} in the video they are grounded, measured with an \emph{anchor}, a frozen copy of the generator, as illustrated in Fig.~\ref{fig:overview}.

\subsection{Problem Formulation}
\label{sec:method:setup}

\textbf{Generation in Video-RAG.} In this setup, a long video is split into fixed-length chunks, and for a query $q$ a retriever selects the top-$k$ chunks, which are concatenated into the video input $x=(c_1,\dots,c_k)$. The generator is a policy $\pi_\theta$ that decodes a response $y\sim\pi_\theta(\cdot\mid q,x)$. During training, each instance provides a reference answer $y^{*}$ and a set $\mathcal{E}$ of annotated evidence intervals, given on the timeline of the concatenated input $x$. The chunks that overlap $\mathcal{E}$ are evidence chunks, and the remaining chunks of $x$, which come from the same video, are distractors.

\smallskip\smallskip\noindent
\textbf{Preference Calibration.} For an input $(q,x)$, we refer to the responses $\{y_i\}_{i=1}^{G}\sim\pi_\theta(\cdot\mid q,x)$ sampled from the generator as its \emph{candidates}, and our goal is to calibrate $\pi_\theta$ so that the more appropriate candidates are also the more likely. Given a criterion $R$ that scores each candidate as $r_i=R(q,x,y_i)$, this can be cast as on-policy reinforcement, in which the advantage of a candidate is its score relative to the group, $\widehat{A}_i=r_i-\frac{1}{G}\sum_{j=1}^{G}r_j$, and a policy-gradient update such as GRPO \cite{shao2024deepseekmath} raises the likelihood of the candidates with a positive advantage while lowering that of the others. This template leaves the criterion $R$ open, and designing it is the problem we address, since $R$ has to score candidates that are sampled anew at every step and to separate a candidate grounded in the evidence from an equally
plausible one grounded in a look-alike distractor.

\subsection{Anchor-Based Candidate Ranking}
\label{sec:method:reward}

We now design the calibration criterion left open. A criterion based only on the outcome, that is, on whether the final answer of a candidate matches the reference answer, is not sufficient. It tells whether the answer is right, but not whether that answer comes from the evidence or from a look-alike distractor. \algname{} obtains this missing signal from an \emph{anchor} $\pi_0$, the generator frozen in its state before training. Each candidate is provided to the anchor as its own answer to the query and the video, and the share of the anchor's attention that then falls on the evidence is taken as a signal of how well the candidate is grounded in the evidence. We design $R$ to combine the two, so that the score $r_i=R(q,x,y_i)$ of a candidate is:
\begin{equation}
r_i = \underbrace{C\big(y_i;\,q,y^{*}\big)}_{\text{outcome-level correctness}}
+ ~~~\lambda ~\cdot \!\!\! \underbrace{S\big(y_i;\,q,x,\mathcal{E},\pi_0\big)}
_{\text{anchored evidence grounding}},
\label{eq:criterion}
\end{equation}
where the first term, $C_i\in(0,1)$, is computed from the answer without the
video, the second, $S_i\in(0,1]$, from the anchor's attention over the video
without the reference answer, and $\lambda$ weights the latter. As a candidate
can be correct without being grounded in the evidence, or grounded in the
evidence and still wrong, the two terms are complementary, and $r_i$ serves as
the reward of $y_i$ in the update above.

\smallskip\smallskip\noindent
\textbf{Outcome-level Correctness.} The first term in Eq.~\eqref{eq:criterion} verifies the answer of a candidate against the reference answer. As a binary verdict would express no preference within a group whose candidates are all judged alike, we grade correctness continuously. A frozen judge\footnote{We use Qwen3.6-35B-A3B as a text-only judge. Its prompt and further details are given in Appendix~\ref{app:impl_details}.}
 receives $(q,y^{*},y_i)$ and is prompted to output \texttt{YES} or \texttt{NO} as its first token, and the logits of the two tokens are converted into:
\begin{equation}
\begin{aligned}
C\big(y_i;\,q,y^{*}\big) = ~&\mathrm{Sigmoid}\left(
\frac{\ell_{\mathrm{YES},i}-\ell_{\mathrm{NO},i}}{\tau}\right) \in (0, 1),\\
&\!\!\!\!\!\!\!\!\!\!\!\ell_{\mathrm{YES},i},\,\ell_{\mathrm{NO},i} = \mathrm{Judge}\big(q,y^{*},y_i\big),
\end{aligned}
\label{eq:correctness}
\end{equation}
where a temperature $\tau>1$ keeps the correctness score from collapsing to $0$
or $1$ and thus preserves score differences among candidates.

\smallskip\smallskip\noindent
\textbf{Anchored Evidence Grounding.} The second term measures where in the video a candidate is grounded. An MLLM encodes the video input $x$ into a sequence of visual tokens $\mathcal{V}$, and it localizes the visual content that a text refers to in the attention that a few of its heads pay to these tokens \cite{khayatkhoei2025mllms, kang2025localization}. \algname{} takes this attention from the anchor. We denote by $\mathcal{H}$ the set of such heads in $\pi_0$, chosen as the attention heads whose attention best localizes the annotated evidence.\footnote{We use $|\mathcal{H}|=3$, as a few heads have been found sufficient for localization \cite{kang2025localization}. The heads are ranked by the AUROC of their attention for the annotated evidence on a calibration subset of the training data and are fixed before training. Refer to Appendix~\ref{app:training} for details.}
Rather than letting the anchor answer the query, we feed $(q,x,y_i)$ to $\pi_0$ with teacher forcing, so that the candidate $y_i$ serves as its response, and collect, over the heads in $\mathcal{H}$, the attention that the positions predicting the tokens of $y_i$ pay to the visual tokens in $\mathcal{V}$. Since the evidence is annotated in time, we partition $\mathcal{V}$ along the timeline of $x$ into temporal units $U$, each $u \in U$ covering one or a few consecutive frames (see Appendix~\ref{app:training} for details), and write $\mathcal{V}_u\subseteq\mathcal{V}$ for the visual tokens of unit $u$. For a candidate $y_i$, the share of the anchor's attention that falls on unit $u$ is:
\begin{equation}
a_{i,u} = \frac{1}{Z_i}
\sum_{v\in\mathcal{V}_u}\sum_{h\in\mathcal{H}}\sum_{t=1}^{|y_i|}
\mathrm{Attn}^{h}_{\pi_0}\big(v \mid q,x,y_{i,<t}\big),
\label{eq:attention}
\end{equation}
where $\mathrm{Attn}^{h}_{\pi_0}(v\mid q,x,y_{i,<t})$ is the attention of head $h$ of the anchor on visual token $v$ when predicting the $t$-th token of $y_i$, and $Z_i$ normalizes the shares to sum to one over $U$. 

Subsequently, the grounding score $S$ in Eq.~\eqref{eq:criterion} is the mass that these shares place on the evidence:
\begin{equation}
S\big(y_i;\,q,x,\mathcal{E},\pi_0\big) = \sum_{u\in U} a_{i,u}\,
\exp\left(-\frac{d_u^{2}}{2\sigma^{2}}\right),
\label{eq:grounding}
\end{equation}
where $d_u$ is the temporal distance from unit $u$ to the nearest interval in $\mathcal{E}$, the ground-truth evidence intervals ($d_u=0$ if they overlap), and $\sigma$ is the kernel bandwidth. The grounding score is thus $1$ when all of the anchor's attention falls on the evidence and decreases as it moves toward the distractors.

The anchor suits this role for two reasons. It only has to assess a given answer rather than choose one, so its attention remains informative even though the distractors confuse it as a generator. It is also frozen, so the policy can raise the grounding score only by changing what it generates.

\subsection{Training under Intra-Video Distractors}
\label{sec:method:learn}

\textbf{Training Inputs.} Calibration requires inputs that contain the evidence together with the distractors that would accompany it at inference, whereas raw retrieval outputs do not guarantee that the evidence is present, and grounding cannot be reinforced without it. For each training instance, we therefore always include the chunks that overlap the gold evidence $\mathcal{E}$, kept as one contiguous block in chronological order, and fill the remaining slots with the non-evidence chunks of the same video that the retriever ranks highest for $q$, kept in the order of their retrieval rank. 

These are the chunks that retrieval itself would place beside the evidence, and they are more distracting than random chunks of the same or of another video. The evidence block is inserted at a random slot of $x$, so that the generator cannot locate the evidence by its position, and $k$ is drawn from $\{3,5,10\}$ in equal proportions across training instances to vary the number of distractors.

\smallskip\smallskip\noindent
\textbf{Policy Update.} At each training step, the policy model $\pi_\theta$ samples $G$ candidate responses for every input, and each of them is scored by Eq. \eqref{eq:criterion}. To calibrate the generator toward the candidates that are ranked highest, we then update $\pi_\theta$ with the clipped GRPO objective \cite{shao2024deepseekmath}, which is written in simplified form as:
\begin{equation}
\begin{aligned}
\mathcal{J}(\theta) &= \mathbb{E}_{i,t}\big[\min(\rho_{i,t}\widehat{A}_i,
\bar{\rho}_{i,t}\widehat{A}_i)\big]
-\beta\,\mathrm{KL}(\pi_\theta\|\pi_0),\\
&\,\,\,\,\,\,\,\,\,\,\,\,\,\,\,\,\,\,\,\,\,\,\,\widehat{A}_i = r_i-\frac{1}{G}\sum_{j=1}^{G}r_j,
\end{aligned}
\label{eq:objective}
\end{equation}
where $\rho_{i,t}$ and $\bar{\rho}_{i,t}$ are the token-level likelihood ratio
and its clipped value, and the advantage $\widehat{A}_i$ centers the score $r_i$
of Eq. \eqref{eq:criterion} within the group of $G$ candidates, without dividing
by the group standard deviation \cite{liu2025understanding}. The KL term keeps
the policy close to the anchor $\pi_0$, and the full objective and implementation details are given in Appendix~\ref{app:training}.

The judge, the anchor, and $\mathcal{E}$ are used only during training, so \algname{} adds no inference overhead.

\section{Experiment}
\label{sec:exp:setup}

\begin{table}[t]
\centering
\caption{Pass@1 comparison on V-RAGBench (in-distribution) and CG-Bench (out-of-distribution). The best results are in bold.}
\label{tab:main_results}
\footnotesize
\setlength{\tabcolsep}{3.4pt}
\resizebox{\textwidth}{!}{%
\begin{tabular}{@{}l cccccc c cccccc@{}}
\toprule
\multirow{2.5}{*}{\textbf{Method}} & \multicolumn{6}{c}{\textbf{V-RAGBench (In-Distribution)}} & & \multicolumn{6}{c}{\textbf{CG-Bench (OOD, End-to-End Retrieval)}} \\
\cmidrule(lr){2-7} \cmidrule(lr){9-14}
 & \textit{Ideal} & $k{=}3$ & $k{=}5$ & $k{=}10$ & \textbf{Noisy Avg.} & \textbf{All Avg.} & & \textit{Ideal} & $k{=}3$ & $k{=}5$ & $k{=}10$ & \textbf{Noisy Avg.} & \textbf{All Avg.} \\
\midrule
\multicolumn{14}{@{}l}{\textit{\textbf{Frontier MLLMs}}} \\
Gemini-3.8-Flash$^\ddagger$ & 0.7733 & 0.6873 & 0.6567 & 0.6200 & 0.6537 & 0.6843 & & 0.6923 & 0.4677 & 0.5065 & 0.5747 & 0.5162 & 0.5606 \\
Gemini-3.1-Flash-Lite$^\ddagger$ & 0.7100 & 0.6109 & 0.5567 & 0.5100 & 0.5577 & 0.5966 & & 0.5769 & 0.3806 & 0.4123 & 0.4221 & 0.4050 & 0.4483 \\
GPT-5.6-luna$^\ddagger$ & 0.5067 & 0.4655 & 0.4367 & 0.4267 & 0.4423 & 0.4587 & & 0.4000 & 0.3302 & 0.3556 & 0.3365 & 0.3407 & 0.3556 \\
Qwen3.8-Omni-Flash$^\ddagger$ & 0.5700 & 0.4982 & 0.5000 & 0.5000 & 0.4994 & 0.5174 & & 0.4586 & 0.3794 & 0.3754 & 0.4112 & 0.3885 & 0.4063 \\
Qwen3.8-Flash$^\ddagger$ & 0.5667 & 0.4909 & 0.4633 & 0.4267 & 0.4594 & 0.4868 & & 0.4730 & 0.3619 & 0.3619 & 0.3873 & 0.3704 & 0.3960 \\
\midrule
\multicolumn{14}{@{}l}{\textit{\textbf{Qwen3-VL-4B-Instruct}}} \\
Base Model & 0.5178 & 0.4145 & 0.3500 & 0.3178 & 0.3592 & 0.3997 & & 0.4720 & 0.3407 & 0.3471 & 0.3471 & 0.3450 & 0.3767 \\
+ SFT & 0.5211 & 0.4291 & 0.4011 & 0.3589 & 0.3954 & 0.4275 & & 0.4582 & 0.3259 & 0.3323 & 0.3122 & 0.3235 & 0.3571 \\
+ RAFT & 0.4811 & 0.4158 & 0.3822 & 0.3478 & 0.3810 & 0.4065 & & 0.4317 & 0.3175 & 0.3344 & 0.3175 & 0.3231 & 0.3503 \\
+ ReOrdering & 0.5178 & 0.3952 & 0.3556 & 0.3467 & 0.3650 & 0.4040 & & 0.4720 & 0.3323 & 0.3450 & 0.3534 & 0.3436 & 0.3757 \\
+ RetROBUST & 0.4911 & 0.4218 & 0.3956 & 0.3589 & 0.3912 & 0.4167 & & 0.4339 & 0.3228 & 0.3206 & 0.3217 & 0.3217 & 0.3497 \\
+ Implicit SFT & 0.4900 & 0.4255 & 0.3878 & 0.3478 & 0.3859 & 0.4125 & & 0.4349 & 0.3175 & 0.3238 & 0.3206 & 0.3206 & 0.3492 \\
\rowcolor{gray!15}
\textbf{+ \algname{} (Ours)} & \textbf{0.6278} & \textbf{0.5115} & \textbf{0.4900} & \textbf{0.4567} & \textbf{0.4853} & \textbf{0.5217} & & \textbf{0.5397} & \textbf{0.3725} & \textbf{0.3704} & \textbf{0.3725} & \textbf{0.3718} & \textbf{0.4138} \\
\midrule
\multicolumn{14}{@{}l}{\textit{\textbf{Gemma-4-E4B-it}}} \\
Base Model & 0.4000 & 0.3770 & 0.3511 & 0.3111 & 0.3455 & 0.3594 & & 0.3122 & 0.2688 & 0.2751 & 0.2709 & 0.2716 & 0.2817 \\
+ SFT & 0.4389 & 0.4036 & 0.3733 & 0.3367 & 0.3703 & 0.3878 & & 0.3704 & 0.2730 & 0.2762 & 0.2720 & 0.2737 & 0.2979 \\
+ RAFT & 0.4222 & 0.3709 & 0.3478 & 0.3267 & 0.3478 & 0.3668 & & 0.3513 & 0.2688 & 0.2762 & 0.2698 & 0.2716 & 0.2915 \\
+ ReOrdering & 0.4000 & 0.3442 & 0.3300 & 0.3178 & 0.3303 & 0.3481 & & 0.3122 & 0.2508 & 0.2825 & 0.2942 & 0.2758 & 0.2849 \\
+ RetROBUST & 0.3744 & 0.3491 & 0.3156 & 0.3000 & 0.3208 & 0.3345 & & 0.3365 & 0.2635 & 0.2656 & 0.2624 & 0.2638 & 0.2820 \\
+ Implicit SFT & 0.4189 & 0.3685 & 0.3544 & 0.3011 & 0.3406 & 0.3606 & & 0.3746 & 0.2762 & 0.2815 & 0.2688 & 0.2755 & 0.3003 \\
\rowcolor{gray!15}
\textbf{+ \algname{} (Ours)} & \textbf{0.5067} & \textbf{0.4812} & \textbf{0.4344} & \textbf{0.4256} & \textbf{0.4461} & \textbf{0.4616} & & \textbf{0.4254} & \textbf{0.3577} & \textbf{0.3365} & \textbf{0.3577} & \textbf{0.3506} & \textbf{0.3693} \\
\bottomrule
\end{tabular}%
}
\end{table}

\noindent\textbf{Datasets.} We train on queries from the V-RAGBench~\cite{lee2026rethinking} training split, building inputs as in Section~\ref{sec:method:learn}. We evaluate on its $300$ test queries\footnote{At $k{=}3$, we exclude the $25$ queries whose evidence spans three or more chunks, so that every input contains at least one distractor.} and on $315$ queries from CG-Bench~\cite{chen2025cg} as an out-of-distribution (OOD) benchmark. On V-RAGBench, the test inputs are built in the same way with a fixed seed for the evidence position. On CG-Bench, the input $x$ consists of the top-$k$ chunks returned by Qwen3-VL-Embedding-8B~\cite{li2026qwen3}, with no guarantee that the evidence is included. All training-based methods use the same training queries, and more details are given in Appendix~\ref{app:impl_details}.

\smallskip\smallskip
\noindent\textbf{Evaluation Protocol.} To separate generation from retrieval, V-RAGBench inputs are built as in Section~\ref{sec:method:learn} and thus always contain the ground-truth evidence, whereas CG-Bench inputs are the top-$k$ chunks returned by the retriever, so the evidence is not guaranteed to be present. We vary the number $k$ of chunks given to the generator over $\{3,5,10\}$, so that a larger $k$ surrounds the evidence with more distractors, and, as a reference, also evaluate with the evidence chunks alone (\textit{Ideal}), which contains no distractor chunks. For both benchmarks, we report the Pass@$1$ accuracy of each setting, the average over the distractor settings (\textit{Noisy Avg.}), and the average over all settings (\textit{All Avg.}).

\smallskip\smallskip
\noindent\textbf{Baselines.}
We compare with two groups. The first consists of five frontier MLLMs evaluated off-the-shelf, showing how strong general-purpose models behave under intra-video distractors. The second covers the main strategies for noise-robust RAG generation, each given the same backbones, LoRA settings, and visual budget as \algname{}. RAFT~\cite{zhang2024raft} and RetROBUST~\cite{yoran2024making} perturb the training contexts, by removing the evidence or mixing in irrelevant chunks, so that the model learns a noise-robust distribution. Implicit SFT~\cite{jin2025long} instead trains directly on raw retrieval outputs and learns from the noise the retriever naturally produces. ReOrdering~\cite{jin2025long} requires no training and rearranges the retrieved chunks at inference to counteract positional bias. We also include Standard SFT, trained on the same inputs as \algname{} with the reference answers as targets, which isolates the gain of our preference calibration from that of the training data construction. The trained baselines are built on the same evidence annotations as \algname{}. Details of each baseline are given in Appendix~\ref{app:baselines}.

\smallskip\smallskip
\noindent\textbf{Implementation Details.} Qwen3-VL-4B-Instruct and Gemma-4-E4B-it are trained with LoRA~\cite{hu2021lora} ($r{=}64$, $\alpha{=}128$), and input videos are split into 120-second chunks. For \algname{}, we sample $G{=}8$ candidates at temperature $1.0$, set $\lambda{=}3.5$, and use Qwen3.6-35B-A3B as the judge of $C_i$ with $\tau{=}2$. For the attention analyses, the grounding heads of each model are selected on training data by the same AUROC-based procedure~\cite{liu2026seeing} as for the anchor. We report mean Pass@$1$ accuracy over three runs at temperature $0.4$, with a single run for the proprietary models marked with $\ddagger$. All answers are open-ended and graded by Gemini-3.1-Flash-Lite, unused in training. Further details, the results re-judged by a GPT-based model, the agreement of the judge with human annotators, and the effect of $\lambda$ are given in Appendices~\ref{app:training}, \ref{app:judge_eval}, and \ref{app:lambda}. 

\label{sec:exp:main}

\needspace{11\baselineskip}
\subsection{Generation Bottleneck in Video-RAG}

\begin{wrapfigure}{r}{0.45\textwidth}
\vspace*{-0.4cm}
    \centering
    \includegraphics[width=1.0\linewidth]{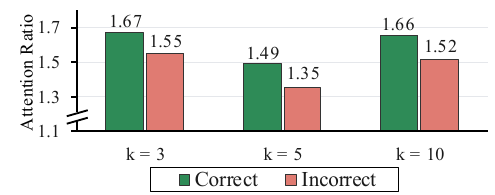}
    \caption{Evidence attention ratio of Qwen3-VL-4B for correct and incorrect responses across $k$.}
    \label{fig:base_att_ratio}
\end{wrapfigure}
We first analyze how intra-video distractors affect generation before training. In Tab.~\ref{tab:main_results}, every model on V-RAGBench falls below its \textit{Ideal} accuracy once distractors are added, even though the evidence is always in the input. Gemma-4-E4B drops from 0.4000 to 0.3111 at $k{=}10$, and even the strongest frontier model, Gemini-3.8-Flash, from 0.7733 to 0.6200. This confirms that a bottleneck of Video-RAG lies in the generation stage. We then examine whether the attention of the generator carries information about these failures. Fig.~\ref{fig:base_att_ratio} compares the attention that Qwen3-VL-4B places on the evidence between correct and incorrect responses. Correct responses place about 8--10\% more attention on the evidence than incorrect ones at every $k$, and the difference is statistically significant (Appendix~\ref{app:grounding}). How strongly a response attends to the evidence is thus informative about its quality, yet a criterion based on outcome-level correctness cannot observe it. This motivates ranking candidates by their evidence grounding in the retrieved video as a complement to correctness.

\subsection{Main Results}
\label{sec:exp:main_results}

\noindent\textbf{Quantitative Results.}
Tab.~\ref{tab:main_results} compares \algname{} with five baselines and five frontier MLLMs. On V-RAGBench, existing baselines bring limited gains. Even the best one, SFT, improves \textit{Noisy Avg.} by only 3.62 points on Qwen3-VL-4B and 2.48 points on Gemma-4-E4B. In contrast, \algname{} achieves the highest accuracy among the methods on the same backbone in every setting, raising \textit{Noisy Avg.} by 12.61 points on Qwen3-VL-4B and 10.06 points on Gemma-4-E4B over the base models. These gains, including those over SFT, are significant under a paired bootstrap that resamples queries (Appendix~\ref{app:fixed_set}). \algname{} also improves \textit{Ideal}. In fact, \textit{Ideal} is not free of interference, since the evidence covers only a short interval of its 120-second chunk and must still be located. The benefit of \algname{} is therefore not limited to inputs with retrieved distractors, as it also attends to the evidence interval within the chunk more often under \textit{Ideal} (Appendix~\ref{app:grounding}).

\algname{} also improves on the out-of-distribution CG-Bench, where chunks are retrieved end-to-end without guaranteed evidence. On Qwen3-VL-4B, all five baselines fall below the base model in \textit{All Avg.}, whereas \algname{} improves it from 0.3767 to 0.4138, and from 0.2817 to 0.3693 on Gemma-4-E4B. With Qwen3-VL-4B, \algname{} reaches an accuracy comparable to that of some frontier models evaluated off-the-shelf, such as GPT-5.6-luna and Qwen3.8-Flash, on both benchmarks. The gain further holds against baselines trained with additional steps (Appendix~\ref{app:sft_epochs}), with end-to-end retrieval on V-RAGBench (Appendix~\ref{app:e2e_retrieval}), and on another backbone (Appendix~\ref{app:2b}).

\smallskip\smallskip
\needspace{13\baselineskip}
\begin{wraptable}{r}{0.46\textwidth}
\vspace*{-0.45cm}
\centering
\caption{Accuracy under distractors on the queries that the base model answers correctly under \textit{Ideal}.}
\label{tab:fixed_set}
\scriptsize
\setlength{\tabcolsep}{4pt}
\begin{tabular}{@{}l l cccc@{}}
\toprule
Backbone & Method & $k{=}3$ & $k{=}5$ & $k{=}10$ & Avg. \\
\midrule
\multirow{3}{*}{Qwen3-VL-4B} & Base & 0.681 & 0.583 & 0.528 & 0.595 \\
 & SFT & 0.612 & 0.583 & 0.521 & 0.571 \\
 & \textbf{\algname{}} & \textbf{0.707} & \textbf{0.689} & \textbf{0.658} & \textbf{0.684} \\
\midrule
\multirow{3}{*}{Gemma-4-E4B} & Base & 0.658 & 0.645 & 0.548 & 0.616 \\
 & SFT & 0.620 & 0.570 & 0.507 & 0.565 \\
 & \textbf{\algname{}} & \textbf{0.730} & \textbf{0.675} & \textbf{0.631} & \textbf{0.678} \\
\bottomrule
\end{tabular}
\end{wraptable}
\textbf{Robustness to Distractors.}
We analyze whether \algname{} makes the generator more robust to distractors, beyond improving its accuracy. A higher accuracy under distractors does not by itself indicate robustness, since a method that answers more queries from the evidence alone will also answer more of them under distractors. To separate the two, we evaluate the methods on the queries that the base model already answers correctly under \textit{Ideal} (Tab.~\ref{tab:fixed_set}), a set chosen independently of any trained model. We then measure how many of these answers are retained once distractors are added. On these queries, \algname{} exceeds SFT, the strongest baseline, under distractors by 11.3 points on both backbones (both $p < 0.001$). SFT even falls below the base model, losing answers the base model already gives. The gap between \algname{} and SFT also holds on the queries that all three models answer correctly (Appendix~\ref{app:fixed_set}).

\begin{figure}[t]
    \centering
    \includegraphics[width=\textwidth]{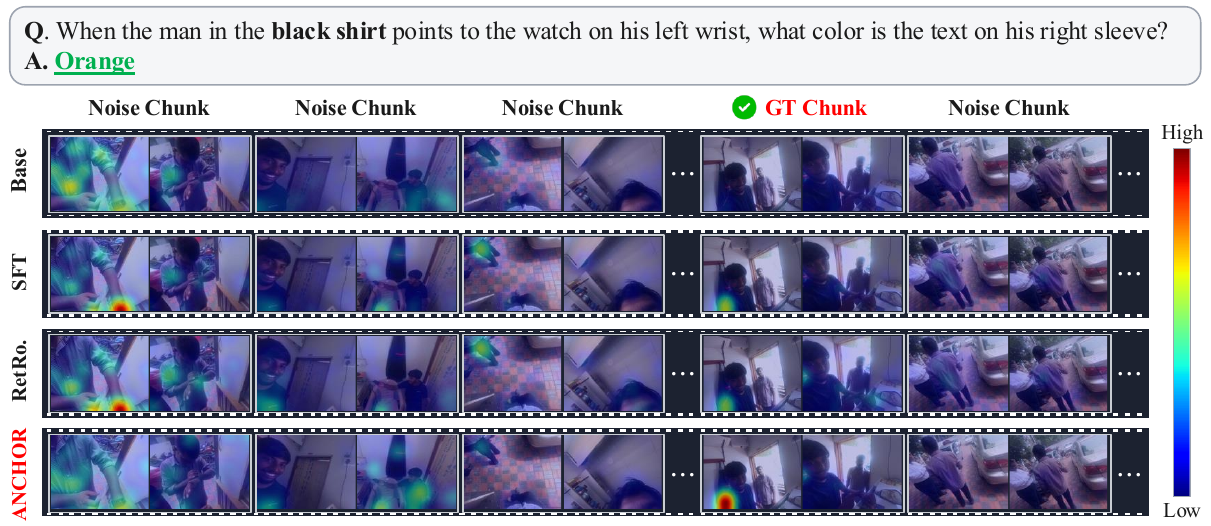}
    \caption{Qualitative comparison of visual attention. Attention over the retrieved chunks during generation. The baselines attend mostly to visually similar noise chunks, whereas \algname{} focuses on the GT chunk and answers correctly (RetRo.\ denotes RetROBUST \cite{yoran2024making}). }
    \label{fig:qual_case}
\end{figure}

\smallskip\smallskip
\needspace{20\baselineskip}
\begin{wrapfigure}{r}{0.46\textwidth}
\vspace*{-0.45cm}
    \centering
    \includegraphics[width=0.85\linewidth]{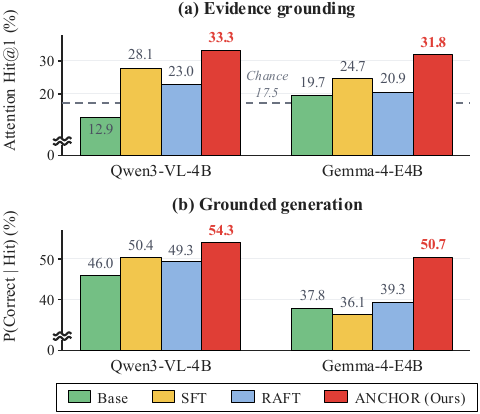}
\caption{Evidence grounding analysis on V-RAGBench. (a) Attention Hit@$1$, the rate at which the attention peak falls within 30 seconds of the evidence interval (dashed line: 17.5\% chance level). (b) Accuracy among the hits, $\mathrm{P}(\text{Correct}\mid\text{Hit})$.}
    \label{fig:gen_attention}
\end{wrapfigure}
\textbf{Evidence Grounding Analysis.}
To examine whether a generator trained with \algname{} draws on the evidence at inference, we follow prior work~\cite{xiao2024can, kang2025localization} and analyze where each model attends while generating its response on V-RAGBench, using grounding heads selected for every model by the same procedure. As a proxy for grounding, we count a response as a \textit{hit} when its attention peak falls within 30 seconds of the evidence interval, although a miss does not imply that the evidence received no attention. In Fig.~\ref{fig:gen_attention}(a), the base models stay near or below the chance level at 12.9\% on Qwen3-VL-4B and 19.7\% on Gemma-4-E4B, while \algname{} achieves the highest hit rate at 33.3\% and 31.8\%. \algname{} also answers correctly most often among the hits, raising $\mathrm{P}(\text{Correct}\mid\text{Hit})$ from 46.0\% to 54.3\% and from 37.8\% to 50.7\% (Fig.~\ref{fig:gen_attention}(b)). SFT also attends to the evidence more often than the base model, though less often than \algname{}, but its accuracy among the hits improves less or even drops. Fig.~\ref{fig:qual_case} visualizes an example, where \algname{} attends to the ground-truth chunk rather than to the distractor and answers correctly.

\needspace{14\baselineskip}
\subsection{Analysis of Reward Design}
\label{sec:exp:reward}

\begin{wraptable}{r}{0.44\textwidth}
\vspace*{-0.45cm}
\centering
\caption{Ablation of \algname{} on V-RAGBench. Combining outcome-level correctness $C_i$ and anchored evidence grounding $S_i$ yields clear gains across ideal and noisy settings.}
\label{tab:ablation_reward}
\scriptsize
\setlength{\tabcolsep}{4pt}
\renewcommand{\arraystretch}{1.1}
\begin{tabular}{@{}l ccc@{}}
\toprule
\textbf{Reward} & \textit{Ideal} & \textbf{Noisy} & \textbf{All} \\
\midrule
Base Model & 0.5178 & 0.3592 & 0.3997 \\
\midrule
Grounding Only ($S_i$) & 0.5367 & 0.4015 & 0.4360 \\
Correctness Only ($C_i$) & 0.5933 & 0.4350 & 0.4755 \\
\rowcolor{gray!15}
\textbf{\algname{} ($C_i + \lambda S_i$, Ours)} & \textbf{0.6278} & \textbf{0.4853} & \textbf{0.5217} \\
\bottomrule
\end{tabular}
\end{wraptable}
\textbf{Reward Components.}
To examine whether each term of Eq.~\eqref{eq:criterion} contributes, Tab.~\ref{tab:ablation_reward} ablates the two terms of \algname{} individually. Using the correctness score $C_i$ alone raises \textit{Noisy} accuracy from 0.3592 to 0.4350, which shows that calibrating preferences toward correct candidates is effective. Using the grounding score $S_i$ alone, which carries no direct signal for answer correctness, still improves \textit{Noisy} accuracy to 0.4015 by favoring candidates whose anchor attention falls on the evidence. Combining the two in \algname{} improves all settings, reaching 0.4853 in \textit{Noisy}. The gain over correctness alone in \textit{All} is 4.62 points, which is significant under a query-level paired bootstrap ($p = 0.004$). Further details, including the grounding analysis of the model trained with correctness alone and the statistical significance tests, are provided in Appendix~\ref{app:reward_ablation}.

\smallskip\smallskip
\needspace{13\baselineskip}
\begin{wraptable}{r}{0.44\textwidth}
\vspace*{-0.45cm}
\centering
\caption{Comparison with GRPO methods using alternative grounding signals on V-RAGBench. Other grounding signals remain below \algname{} in all settings.}
\label{tab:grounding_signals}
\scriptsize
\setlength{\tabcolsep}{4.5pt}
\renewcommand{\arraystretch}{1.1}
\begin{tabular}{@{}l ccc@{}}
\toprule
\textbf{Reward} & \textit{Ideal} & \textbf{Noisy} & \textbf{All} \\
\midrule
Base Model & 0.5178 & 0.3592 & 0.3997 \\
Ext. LLM Score Only & 0.5611 & 0.3604 & 0.4116 \\
\midrule
$C_i$ + Ext. Judge & 0.5533 & 0.4392 & 0.4684 \\
$C_i$ + Self-Judge & 0.5622 & 0.4396 & 0.4709 \\
\rowcolor{gray!15}
\textbf{\algname{} ($C_i + \lambda S_i$, Ours)} & \textbf{0.6278} & \textbf{0.4853} & \textbf{0.5217} \\
\bottomrule
\end{tabular}
\end{wraptable}
\textbf{Alternative Grounding Signals.}
Evidence grounding can also be estimated without attention, by prompting a judge to grade how well each candidate is supported by frames sampled from the evidence intervals. Tab.~\ref{tab:grounding_signals} compares \algname{} with three such judge-based signals. A single score from an external LLM that replaces both terms improves \textit{Ideal} to 0.5611 but leaves \textit{Noisy} at 0.3604, close to the base model. Retaining $C_i$ and replacing only $S_i$ with a grounding score from an external LLM or from the anchor $\pi_0$ prompted as a judge yields 0.4392 and 0.4396 in \textit{Noisy}. These judge scores are mapped onto the distribution of $S_i$ by quantiles and combined with the same weight, so both alternatives are as dense as $S_i$. They nevertheless stay at the level of correctness alone in Tab.~\ref{tab:ablation_reward} and well below the 0.4853 of \algname{}, which indicates that the gain comes from what the attention signal measures rather than from adding a second continuous term. We attribute this gap to the kind of signal each provides. A judge assesses the content of a candidate, and content alone may not identify its source, since a candidate drawn from a visually similar distractor can describe the same scene and entities as one drawn from the evidence. This ambiguity is likely to remain even if the judge is given more of the input, as it would still have to tell visually similar segments apart from the text of the candidate. The anchor attention instead indicates which segment of the input each candidate is tied to, which can help separate such candidates.

\needspace{14\baselineskip}
\subsection{Integration with Video-RAG Pipelines}
\label{sec:exp:agent}
\smallskip\smallskip

\begin{wrapfigure}{r}{0.46\textwidth}
\vspace*{-0.4cm}
    \centering
    \includegraphics[width=1.0\linewidth]{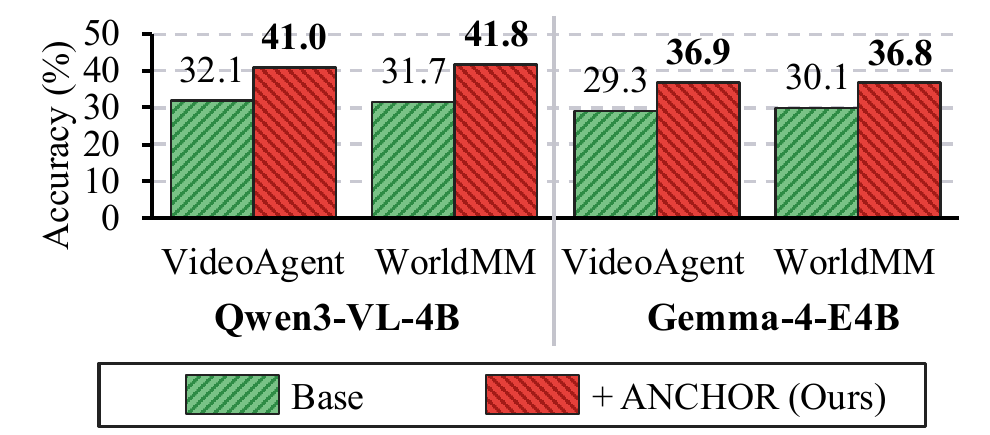}
\caption{Accuracy of VideoAgent and WorldMM on V-RAGBench with the base models and with those trained with \algname{}.}
    \label{fig:agent_results}
\end{wrapfigure}
Prior work on Video-RAG changes what the generator receives, through agentic retrieval or frame selection. We therefore examine whether \algname{} complements them and brings further gains when combined.

\smallskip\smallskip
\noindent\textbf{Agentic Retrieval.}
Agentic frameworks retrieve over multiple steps, but their final answer is still produced by a generator that reads the retrieved chunks. We therefore replace this generator with one trained with \algname{} in two frameworks, VideoAgent~\cite{wang2024videoagent} and WorldMM~\cite{yeo2026worldmm}. As shown in Fig.~\ref{fig:agent_results}, accuracy improves by 8.9 and 10.1 points on Qwen3-VL-4B and by 7.6 and 6.7 points on Gemma-4-E4B, so the gain of \algname{} carries over to agentic pipelines.

\smallskip\smallskip
\needspace{11\baselineskip}
\begin{wraptable}{r}{0.48\textwidth}
\vspace*{-0.45cm}
\centering
\caption{Comparison and combination with query-aware frame selection on V-RAGBench (Qwen3-VL-4B). Here, AKS~\cite{tang2025adaptive} reduces the $k{=}10$ input from 90.3K to 46.1K tokens.}
\scriptsize
\label{tab:compression}
\setlength{\tabcolsep}{7pt}
\renewcommand{\arraystretch}{1.2}
\begin{tabular}{@{}l ccc@{}}
\toprule
\textbf{Method} & \textbf{Ideal} & \textbf{Noisy} & \textbf{All} \\
\midrule
Base Model & 0.5178 & 0.3592 & 0.3997 \\
\quad + AKS & 0.4911 & 0.3710 & 0.4017 \\
\rowcolor{gray!15}
\quad + \textbf{\algname{}} & \textbf{0.6278} & 0.4853 & \textbf{0.5217} \\
\rowcolor{gray!15}
\quad + AKS \& \textbf{\algname{}} & 0.6100 & \textbf{0.4910} & 0.5214 \\
\bottomrule
\end{tabular}
\end{wraptable}
\textbf{Frame Selection.}
Frame selection keeps only the frames relevant to the query before generation. Tab.~\ref{tab:compression} compares \algname{} with AKS~\cite{tang2025adaptive}, which selects query-relevant keyframes. \algname{} alone reaches 0.4853 in \textit{Noisy}, well above the 0.3710 of AKS, so training the generator is more effective here than filtering its input. The two also combine: with AKS, \algname{} reaches 0.4910 in \textit{Noisy} while reading about half of the tokens at $k{=}10$. \algname{} also keeps most of its gain under token compression (Appendix~\ref{app:compression}).

\section{Conclusion}
\label{sec:conclusion}

We showed that distractor interference creates a generation bottleneck in Video-RAG, even when the evidence is correctly retrieved. To address this, we proposed \algname{}, which ranks candidates by outcome-level correctness and evidence grounding, measured with a frozen anchor, and reinforces the higher-ranked ones. It improves accuracy under distractors on two backbones, transfers to an OOD benchmark, and complements existing pipelines without inference overhead, showing that preference calibration is key to robust generation in the Video-RAG setup.

\section*{LLM Usage Statement}

We used Claude (Anthropic) for code development, graph visualization, manuscript editing, and verification of the cited references. We also used ChatGPT (OpenAI) to obtain feedback on drafts. LLMs are also part of the method and its evaluation. Qwen3.6-35B-A3B serves as the training judge that scores outcome-level correctness, and Gemini-3.1-Flash-Lite and GPT-6-luna grade the answers at evaluation. The evaluated models are listed in Tab.~\ref{tab:main_results}. All research decisions, including problem formulation, method design, experimental setup, and interpretation of results, were made by the authors.

\bibliographystyle{plainnat}
\bibliography{references}

\clearpage
\appendix

\noindent This appendix provides additional details on \algname{}. Sec.~\ref{app:impl_details} provides the implementation details of training, the baselines, and evaluation, and Sec.~\ref{app:additional} reports additional experiments and analyses that support the results of the main text.

\section{Implementation Details}
\label{app:impl_details}

\subsection{Training}
\label{app:training}

\noindent\textbf{Datasets.} V-RAGBench~\cite{lee2026rethinking} consists of queries drawn from 216 long egocentric videos, where each query is tied to evidence that does not recur elsewhere in the video. CG-Bench~\cite{chen2025cg} covers open-domain videos collected from the internet, which span 14 categories such as life records, gaming, art and culture, music and TV shows, sports, and driving, and each question is annotated with the clue intervals that support the answer. From CG-Bench, we use 315 perception queries with a single clue interval, drawn from 153 videos of at least 40 minutes. For the V-RAGBench training set, $k$ is drawn from $\{3, 5, 10\}$ in equal proportion, and the evidence block is inserted at a random slot. All videos are split into 120-second chunks, each encoded into about 8.4K to 9K visual tokens on both backbones, so an input with $k{=}10$ chunks amounts to about 90K tokens. The same budget is used for training and evaluation.

\noindent\textbf{Model specification.} Tab.~\ref{tab:models} lists the open-weight and proprietary models used in our experiments.

\begin{table}[t]
\centering
\caption{Models used in our experiments.}
\label{tab:models}
\footnotesize
\setlength{\tabcolsep}{10pt}
\begin{tabular}{@{}l l l@{}}
\toprule
\textbf{Model} & \textbf{Checkpoint} & \textbf{Purpose} \\
\midrule
\multicolumn{3}{@{}l}{\textit{Open-weight models}} \\
Qwen3-VL-4B-Instruct & Qwen/Qwen3-VL-4B-Instruct & Generator backbone \\
Gemma-4-E4B-it & google/gemma-4-E4B-it & Generator backbone \\
Gemma-4-E2B-it & google/gemma-4-E2B-it & Smaller generator backbone (Sec.~\ref{app:2b}) \\
Qwen3-VL-Embedding-8B & Qwen/Qwen3-VL-Embedding-8B & Retriever for training and evaluation inputs \\
Qwen3-VL-Embedding-2B & Qwen/Qwen3-VL-Embedding-2B & Alternative retriever (Sec.~\ref{app:e2e_retrieval}) \\
Qwen3.6-35B-A3B & Qwen/Qwen3.6-35B-A3B & Training judge for the correctness score \\
\midrule
\multicolumn{3}{@{}l}{\textit{Proprietary models}} \\
Gemini-3.8-Flash & gemini-3.8-flash & Frontier model \\
Gemini-3.1-Flash-Lite & gemini-3.1-flash-lite & Frontier model \& Evaluation judge \\
Qwen3.8-Omni-Flash & qwen/qwen3.8-omni-flash & Frontier model \\
Qwen3.8-Flash & qwen/qwen3.8-flash & Frontier model \\
GPT-5.6-luna & gpt-5.6-luna & Frontier model \\
GPT-6-luna & 
gpt-6-luna & Second evaluation judge (Sec.~\ref{app:judge_eval}) \\
\bottomrule
\end{tabular}
\end{table}

\noindent\textbf{Outcome-level correctness.}
The judge runs at temperature $0$ without reasoning, so that the first generated token is the verdict, and $C_i$ is computed from the logits of the \texttt{YES} and \texttt{NO} tokens at that position. Its prompt is given in Fig.~\ref{fig:prompt_judge}.

\noindent\textbf{Anchored evidence grounding.}
We feed $(q, x, y_i)$ into the frozen anchor $\pi_0$ with teacher forcing and read the attention from the response positions to the visual tokens on its grounding heads. A temporal unit is the smallest span of video that a group of visual tokens covers. It is fixed by the video tokenizer of each model and is not a design choice of ours. It corresponds to one temporal patch for Qwen3-VL (2 seconds) and to one frame for Gemma-4 (3.75 seconds).

\noindent\textbf{Grounding heads.}
Following prior work that identifies a few attention heads localizing the content that a text refers to~\cite{wu2025retrieval,kang2025localization}, we select three heads per model by the AUROC with which their attention localizes the annotated evidence on calibration inputs from the training split. The selected heads lie in layer 23 for Qwen3-VL-4B-Instruct and in layers 23 and 29 for Gemma-4-E4B-it. For the grounding score, they are fixed before training.

\noindent\textbf{Training objective.}
\label{app:objective}
In full, the objective of \algname{} is averaged over the $N = \sum_i |y_i|$ response tokens in the batch:
\begin{equation}
\begin{aligned}
    \mathcal{J}(\theta) &= \frac{1}{N} \sum_{i} \sum_{t=1}^{|y_i|} \big( \ell_{i,t} - \beta\, k_{i,t} \big), \\
    \ell_{i,t} &= \min\big(\rho_{i,t}\widehat{A}_i,\ \bar{\rho}_{i,t}\,\widehat{A}_i\big),
\end{aligned}
\label{eq:grpo_token}
\end{equation}
where $\rho_{i,t}$ is the ratio between the probabilities that the current policy and the policy before the update assign to token $y_{i,t}$, $\bar{\rho}_{i,t}$ is its value clipped to $[1-\epsilon, 1+\epsilon]$, and $k_{i,t}$ is a per-token estimate of the KL divergence from the anchor $\pi_0$, computed as $s_{i,t} - \log s_{i,t} - 1$ with $s_{i,t} = \pi_0(y_{i,t}) / \pi_\theta(y_{i,t})$. We use $\epsilon = 0.2$ and $\beta = 0.001$.

\noindent\textbf{Training hyperparameters.}
LoRA adapters ($r = 64$, $\alpha = 128$) are attached to all linear projections of the language model and merged into the base weights for inference. Each training step uses a batch of 12 inputs, and for each input, we sample $G = 8$ candidates with temperature $1.0$ and at most 256 new tokens. The grounding score in Eq.~(4) uses a kernel bandwidth of $\sigma = 4$ seconds. We use AdamW with learning rate $5 \times 10^{-5}$, weight decay $0.01$, a constant schedule, gradient clipping at 1.0, and no warm-up. Training runs for 75 steps on three NVIDIA H200 GPUs.

\subsection{Baselines}
\label{app:baselines}

\noindent\textbf{Training baselines.}
All trained baselines use the same backbones, LoRA configuration, visual budget, and training queries as \algname{}, with the reference answer as the target. RAFT replaces the evidence with hard negatives in 50\% of the training queries. RetROBUST mixes evidence, low-ranked, and random chunks in equal proportion. Implicit SFT uses the top-$k$ chunks returned by the retriever. ReOrdering is training-free and follows the same setup as prior work~\cite{jin2025long}. The supervised baselines use AdamW with learning rate $5 \times 10^{-5}$, weight decay 0.01, a cosine schedule with 3\% warm-up, gradient clipping at 1.0, a batch of 8 inputs, and 112 optimizer steps. This matches the number of training inputs used for ANCHOR.

\noindent\textbf{Proprietary models.}
The models marked with $\ddagger$ in Tab.~\ref{tab:main_results} are proprietary and are evaluated through their APIs. GPT-5.6-luna does not take video input through the API, so the frames of each chunk are sent as images, following common practice~\cite{chen2025cg,fu2025video}. On CG-Bench, the content filter of the provider refused 22 of the 1{,}260 inputs for each of Gemini-3.8-Flash, Gemini-3.1-Flash-Lite, and Qwen3.8-Omni-Flash, and we exclude them when computing the accuracies of these three models in Tab.~\ref{tab:main_results}. Counting them as all correct or all incorrect changes \textit{All Avg.} by at most 1.1 points and does not alter the ranking of the frontier models. The two frontier models that we compare \algname{} with in the main text, GPT-5.6-luna and Qwen3.8-Flash, have no refused inputs.

\subsection{Evaluation}
\label{app:eval_details}

\noindent\textbf{Metrics.}
\textit{Noisy Avg.} and \textit{All Avg.} are averaged over evaluations. On V-RAGBench, they cover the 875 distractor evaluations and all 1{,}175 evaluations including \textit{Ideal}, respectively. On CG-Bench, they cover 945 and 1{,}260 evaluations.

\noindent\textbf{Prompts.}
\label{app:prompts}
Fig.~\ref{fig:prompt_gen} shows the prompt given to the generator and Fig.~\ref{fig:prompt_judge} shows the judge prompt.

\begin{figure}[t]
\centering
\begin{tcolorbox}[
    colback=blue!3!white,
    colframe=blue!40!black,
    title=\textbf{Generation Prompt},
    fonttitle=\small\bfseries,
    coltitle=white,
    fontupper=\footnotesize,
    arc=2mm,
    boxrule=0.8pt,
    left=4pt, right=4pt, top=4pt, bottom=4pt,
    toptitle=2pt, bottomtitle=2pt
]
{[}Chunk 1{]}\texttt{<video\_1>} {[}Chunk 2{]}\texttt{<video\_2>} \dots{} {[}Chunk \texttt{\{num\_chunks\}}{]}\texttt{<video\_K>} \\[0.3em]
Question: \texttt{\{question\}} \\[0.3em]
The \texttt{\{num\_chunks\}} video clips above were related video segments for this question. Some clips may be irrelevant. Answer the question concisely based on the relevant clip(s).
\end{tcolorbox}
\caption{Prompt given to the generator. }
\label{fig:prompt_gen}
\end{figure}

\begin{figure}[t]
\centering
\begin{tcolorbox}[
    colback=blue!3!white,
    colframe=blue!40!black,
    title=\textbf{Judge Prompt},
    fonttitle=\small\bfseries,
    coltitle=white,
    fontupper=\footnotesize,
    arc=2mm,
    boxrule=0.8pt,
    left=4pt, right=4pt, top=4pt, bottom=4pt,
    toptitle=2pt, bottomtitle=2pt
]
You are a strict evaluator judging whether a candidate answer to a question about video content is correct, using a reference answer as the ground truth.

\vspace{0.5em}
Question: \texttt{\{question\}} \\[0.2em]
Reference Answer: \texttt{\{reference\}} \\[0.2em]
Candidate Answer: \texttt{\{candidate\}}

\vspace{0.5em}
Evaluation criteria:
\begin{itemize}\setlength{\itemsep}{0pt}\setlength{\parskip}{0pt}
    \item YES: The candidate answer captures the key factual content of the reference answer. It does not need to match word-for-word, but must convey the core information. Some additional details or differences in phrasing are acceptable.
    \item NO: The candidate answer is factually wrong, contradicts the reference, misses the central point, is vague or generic where the reference is specific, or admits it cannot answer the question when the reference provides a clear answer.
\end{itemize}

Important: Focus on whether the essential facts match, not surface-level wording. A shorter answer that gets the key facts right is YES. A longer answer that misses the main point is NO.

\vspace{0.5em}
Answer with ONLY ``YES'' or ``NO'' followed by a one-sentence reason. \\[0.2em]
Format: {[}YES/NO{]}: {[}REASON{]}
\end{tcolorbox}
\caption{Prompt given to the judge model.}
\label{fig:prompt_judge}
\end{figure}

\section{Additional Experiments and Analyses}
\label{app:additional}

\begin{table}[t]
\centering
\caption{Results of Tab.~\ref{tab:main_results} re-judged by GPT-6-luna. $\ddagger$: API evaluation; bold: best per backbone group.}
\label{tab:judges}
\footnotesize
\setlength{\tabcolsep}{3.4pt}
\resizebox{\textwidth}{!}{%
\begin{tabular}{@{}l cccccc c cccccc@{}}
\toprule
\multirow{2.5}{*}{\textbf{Method}} & \multicolumn{6}{c}{\textbf{V-RAGBench (In-Distribution)}} & & \multicolumn{6}{c}{\textbf{CG-Bench (OOD, End-to-End Retrieval)}} \\
\cmidrule(lr){2-7} \cmidrule(lr){9-14}
 & \textit{Ideal} & $k{=}3$ & $k{=}5$ & $k{=}10$ & \textbf{Noisy Avg.} & \textbf{All Avg.} & & \textit{Ideal} & $k{=}3$ & $k{=}5$ & $k{=}10$ & \textbf{Noisy Avg.} & \textbf{All Avg.} \\
\midrule
\multicolumn{14}{@{}l}{\textit{\textbf{Frontier MLLMs}}} \\
Gemini-3.8-Flash$^\ddagger$ & 0.7033 & 0.6436 & 0.6167 & 0.5900 & 0.6160 & 0.6383 & & 0.6378 & 0.4290 & 0.4838 & 0.5390 & 0.4839 & 0.5224 \\
Gemini-3.1-Flash-Lite$^\ddagger$ & 0.6533 & 0.5309 & 0.4900 & 0.4567 & 0.4914 & 0.5328 & & 0.5160 & 0.3323 & 0.3539 & 0.3766 & 0.3543 & 0.3947 \\
GPT-5.6-luna$^\ddagger$ & 0.4533 & 0.4036 & 0.3667 & 0.3567 & 0.3749 & 0.3949 & & 0.3492 & 0.2730 & 0.2889 & 0.2825 & 0.2815 & 0.2984 \\
Qwen3.8-Omni-Flash$^\ddagger$ & 0.5100 & 0.4436 & 0.4400 & 0.4500 & 0.4446 & 0.4613 & & 0.3949 & 0.3280 & 0.3366 & 0.3465 & 0.3370 & 0.3515 \\
Qwen3.8-Flash$^\ddagger$ & 0.4800 & 0.3891 & 0.3967 & 0.3400 & 0.3749 & 0.4017 & & 0.3968 & 0.2984 & 0.3175 & 0.3429 & 0.3196 & 0.3389 \\
\midrule
\multicolumn{14}{@{}l}{\textit{\textbf{Qwen3-VL-4B-Instruct}}} \\
Base Model & 0.4267 & 0.3285 & 0.2811 & 0.2511 & 0.2857 & 0.3217 & & 0.4201 & 0.2857 & 0.2984 & 0.3005 & 0.2949 & 0.3262 \\
+ SFT & 0.4467 & 0.3564 & 0.3433 & 0.3022 & 0.3333 & 0.3623 & & 0.4042 & 0.2804 & 0.2921 & 0.2720 & 0.2815 & 0.3122 \\
+ RAFT & 0.4056 & 0.3600 & 0.3178 & 0.2933 & 0.3227 & 0.3438 & & 0.3788 & 0.2730 & 0.2847 & 0.2614 & 0.2730 & 0.2995 \\
+ ReOrdering & 0.4267 & 0.3152 & 0.2944 & 0.2789 & 0.2956 & 0.3291 & & 0.4201 & 0.2825 & 0.2952 & 0.3026 & 0.2935 & 0.3251 \\
+ RetROBUST & 0.4100 & 0.3782 & 0.3411 & 0.2944 & 0.3368 & 0.3555 & & 0.3799 & 0.2720 & 0.2677 & 0.2730 & 0.2709 & 0.2981 \\
+ Implicit SFT & 0.4156 & 0.3661 & 0.3256 & 0.2822 & 0.3234 & 0.3470 & & 0.3820 & 0.2688 & 0.2825 & 0.2751 & 0.2755 & 0.3021 \\
\rowcolor{gray!15}
\textbf{+ \algname{} (Ours)} & \textbf{0.5678} & \textbf{0.4691} & \textbf{0.4533} & \textbf{0.4022} & \textbf{0.4408} & \textbf{0.4732} & & \textbf{0.5048} & \textbf{0.3354} & \textbf{0.3217} & \textbf{0.3291} & \textbf{0.3287} & \textbf{0.3728} \\
\midrule
\multicolumn{14}{@{}l}{\textit{\textbf{Gemma-4-E4B-it}}} \\
Base Model & 0.3056 & 0.3030 & 0.2789 & 0.2422 & 0.2739 & 0.2820 & & 0.2889 & 0.2328 & 0.2265 & 0.2339 & 0.2310 & 0.2455 \\
+ SFT & 0.3533 & 0.3164 & 0.2878 & 0.2667 & 0.2895 & 0.3058 & & 0.3122 & 0.2339 & 0.2296 & 0.2339 & 0.2325 & 0.2524 \\
+ RAFT & 0.3489 & 0.3006 & 0.2733 & 0.2611 & 0.2777 & 0.2959 & & 0.2984 & 0.2265 & 0.2254 & 0.2286 & 0.2268 & 0.2447 \\
+ ReOrdering & 0.3056 & 0.2752 & 0.2700 & 0.2667 & 0.2705 & 0.2794 & & 0.2889 & 0.2201 & 0.2402 & 0.2529 & 0.2377 & 0.2505 \\
+ RetROBUST & 0.2978 & 0.2727 & 0.2367 & 0.2278 & 0.2450 & 0.2584 & & 0.2836 & 0.2222 & 0.2265 & 0.2212 & 0.2233 & 0.2384 \\
+ Implicit SFT & 0.3367 & 0.2873 & 0.2767 & 0.2378 & 0.2667 & 0.2845 & & 0.3058 & 0.2339 & 0.2381 & 0.2254 & 0.2325 & 0.2508 \\
\rowcolor{gray!15}
\textbf{+ \algname{} (Ours)} & \textbf{0.4478} & \textbf{0.4412} & \textbf{0.4089} & \textbf{0.3756} & \textbf{0.4076} & \textbf{0.4179} & & \textbf{0.3958} & \textbf{0.3132} & \textbf{0.3016} & \textbf{0.3259} & \textbf{0.3136} & \textbf{0.3341} \\
\bottomrule
\end{tabular}%
}
\end{table}

\subsection{Judge Reliability}
\label{app:judge_eval}

As all answers are open-ended, correctness cannot be decided by string matching and is graded by an LLM judge. The main results use Gemini-3.1-Flash-Lite, a different model from the training judge (Qwen3.6-35B-A3B). We support the reliability of this protocol in two ways, with a second judge and with human annotation.

\noindent\textbf{Second judge.}
To check that the results do not depend on the judge, we re-judge the same responses with a judge from a different provider, GPT-6-luna (Tab.~\ref{tab:judges}). This judge is stricter, and all accuracies are lower than in Tab.~\ref{tab:main_results}. The ranking is nevertheless unchanged. \algname{} remains the best method in every setting on both backbones, and its \textit{Noisy Avg.} on V-RAGBench is 15.5 and 13.4 points above the base models.

\noindent\textbf{Human annotation.}
We further verify the evaluation judge against human labels. Every sampled response is labeled independently by two annotators. All annotators are adults studying science or engineering whose English is at the C2 level of the CEFR scale, and their pay exceeds the U.S. federal minimum wage. We sample 400 responses at random, corresponding to a 95\% confidence interval with a margin of $\pm 5$ points over the full set of about 110K judged responses behind Tab.~\ref{tab:main_results}, with stratification over dataset, model group, input setting, and judge verdict. Each annotator decides whether the response is correct without access to the other annotator's label. The two annotators agree on 98.0\% of the responses (Cohen's $\kappa = 0.958$, almost perfect agreement), and a third annotator resolves the remaining 8. Against the resolved labels, Gemini-3.1-Flash-Lite, the judge of the main results, agrees on 99.0\% of the responses ($\kappa = 0.979$, 95\% CI $[0.956, 0.995]$), and its accuracy on the sample equals that of the human labels (0.375), indicating that the accuracies in Tab.~\ref{tab:main_results} reflect human judgment. 

\subsection{Details of the Grounding Analysis}
\label{app:grounding}

\noindent\textbf{Attention ratio.}
The attention ratio in Fig.~\ref{fig:base_att_ratio} compares the attention that an evidence chunk receives with that of a non-evidence chunk,
\begin{equation}
    R = \frac{e / m}{(1 - e) / (k - m)},
\end{equation}
where $m$ is the number of evidence chunks among the $k$ input chunks and $e$ is the share of visual attention that falls on them, so that $R = 1$ means that an evidence chunk is attended to as much as any other chunk. For each test input, we sample eight responses from Qwen3-VL-4B-Instruct at temperature 1.0. For each input with both correct and incorrect responses among them, we compare the mean log-ratios of the two groups with a Wilcoxon signed-rank test over inputs. The difference is significant at every $k$ ($p = 6.5 \times 10^{-3}$, $2.1 \times 10^{-4}$, and $6.9 \times 10^{-5}$ for $k = 3, 5, 10$).

\needspace{13\baselineskip}
\begin{wraptable}{r}{0.4\textwidth}
\vspace*{-0.45cm}
\centering
\caption{Grounding analysis under \textit{Ideal}, in \%. \textit{Hit}: the attention peak falls within 10 seconds of the evidence interval (33.0\% by chance).}
\label{tab:ideal_spanhit}
\scriptsize
\setlength{\tabcolsep}{6pt}
\begin{tabular}{@{}l l cc@{}}
\toprule
Backbone & Method & Hit & P(Cor.$\mid$Hit) \\
\midrule
\multirow{4}{*}{Qwen3-VL-4B} & Base & 26.7 & 56.3 \\
 & SFT & 40.7 & 58.2 \\
 & RAFT & 36.7 & 57.3 \\
 & \algname{} & \textbf{49.7} & \textbf{63.1} \\
\midrule
\multirow{4}{*}{Gemma-4-E4B} & Base & 46.0 & 40.6 \\
 & SFT & 47.3 & 43.7 \\
 & RAFT & 45.0 & 43.0 \\
 & \algname{} & \textbf{57.3} & \textbf{51.7} \\
\bottomrule
\end{tabular}
\end{wraptable}
\textbf{Hit and chance level.}
For each response, we aggregate the attention from the response tokens to the video tokens into a distribution over the input timeline, using the grounding heads of the model that generated it. A response is a hit when the peak of this distribution lies within 30 seconds of the ground-truth evidence. The chance level is the average fraction of the input timeline covered by the evidence extended by 30 seconds on each side, which is 17.5\% over the 875 distractor evaluations.

\noindent\textbf{Evidence localization under \textit{Ideal}.}
Under \textit{Ideal}, the input contains only the evidence chunks, and a 30-second tolerance would cover a large part of it. Tab.~\ref{tab:ideal_spanhit} therefore uses a 10-second tolerance, for which the chance level is 33.0\%. On Qwen3-VL-4B, \algname{} raises the hit rate from 26.7\% to 49.7\% and the accuracy among the hits from 56.3\% to 63.1\%. On Gemma-4-E4B, it raises them from 46.0\% to 57.3\% and from 40.6\% to 51.7\%. Even without distractors, the evidence still has to be found within its chunk, and \algname{} attends to it more often.

\needspace{15\baselineskip}
\subsection{Details of the Robustness Analysis}
\label{app:fixed_set}

\begin{wraptable}[11]{r}{0.5\textwidth}
\vspace*{-0.45cm}
\centering
\caption{Accuracy under distractors on the queries answered correctly in \textit{Ideal} by Base, SFT, and \algname{}.}
\label{tab:fixed_set_inter}
\scriptsize
\setlength{\tabcolsep}{5pt}
\begin{tabular}{@{}l l cccc@{}}
\toprule
Backbone & Method & $k{=}3$ & $k{=}5$ & $k{=}10$ & Avg. \\
\midrule
\multirow{3}{*}{Qwen3-VL-4B} & Base & 0.673 & 0.606 & 0.547 & 0.607 \\
 & SFT & 0.745 & 0.682 & 0.627 & 0.682 \\
 & \textbf{\algname{}} & \textbf{0.782} & \textbf{0.768} & \textbf{0.703} & \textbf{0.750} \\
\midrule
\multirow{3}{*}{Gemma-4-E4B} & Base & 0.763 & 0.732 & 0.596 & 0.696 \\
 & SFT & 0.799 & 0.737 & 0.636 & 0.723 \\
 & \textbf{\algname{}} & \textbf{0.877} & \textbf{0.768} & \textbf{0.728} & \textbf{0.790} \\
\bottomrule
\end{tabular}
\end{wraptable}
\textbf{Query sets.} Tab.~\ref{tab:fixed_set} evaluates the three methods on the same queries, those that the base model answers correctly in \textit{Ideal} in at least two of three runs. Tab.~\ref{tab:fixed_set_inter} reports a second set, the queries answered correctly in \textit{Ideal} in at least two of three runs by Base, SFT, and \algname{}. As every compared model answers these queries correctly without distractors, the differences under distractors reflect how well each model retains its answers rather than how many queries it can solve.

\needspace{19\baselineskip}
\begin{wraptable}{r}{0.48\textwidth}
\vspace*{-0.1cm}
\centering
\caption{Significance of the gains on the full V-RAGBench query set. Each entry is the gain of \algname{} over the method in the row, in points, with its 95\% confidence interval.}
\label{tab:bootstrap}
\scriptsize
\setlength{\tabcolsep}{2pt}
\begin{tabular}{@{}l l cc@{}}
\toprule
Backbone & Method & \textbf{Noisy Avg.} & \textbf{All Avg.} \\
\midrule
\multirow{6}{*}{Qwen3-VL-4B} & Base Model & 12.6 $[8.3, 16.9]$ & 12.2 $[8.3, 16.1]$ \\
 & SFT & 9.0 $[4.7, 13.3]$ & 9.4 $[5.4, 13.5]$ \\
 & RAFT & 10.4 $[6.4, 14.6]$ & 11.5 $[7.7, 15.3]$ \\
 & ReOrdering & 12.0 $[7.6, 16.5]$ & 11.8 $[7.8, 15.7]$ \\
 & RetROBUST & 9.4 $[5.3, 13.6]$ & 10.5 $[6.6, 14.4]$ \\
 & Implicit SFT & 9.9 $[5.9, 14.0]$ & 10.9 $[7.2, 14.8]$ \\
\midrule
\multirow{6}{*}{Gemma-4-E4B} & Base Model & 10.1 $[6.1, 14.0]$ & 10.2 $[6.6, 13.7]$ \\
 & SFT & 7.6 $[3.6, 11.3]$ & 7.4 $[3.6, 10.9]$ \\
 & RAFT & 9.8 $[5.8, 13.7]$ & 9.5 $[5.7, 13.2]$ \\
 & ReOrdering & 11.6 $[7.5, 15.7]$ & 11.3 $[7.7, 15.0]$ \\
 & RetROBUST & 12.5 $[8.2, 16.9]$ & 12.7 $[8.6, 16.8]$ \\
 & Implicit SFT & 10.6 $[6.6, 14.4]$ & 10.1 $[6.3, 13.8]$ \\
\bottomrule
\end{tabular}
\end{wraptable}
\textbf{Significance test.}
All confidence intervals are obtained with a paired bootstrap over queries with 5{,}000 resamples. The same queries appear in every $k$ setting, so each resample draws queries rather than individual evaluations. For each resample, the accuracies of the two compared methods are recomputed over all evaluations of the drawn queries, in the same way as \textit{Noisy Avg.} We report the 95\% interval of their difference, with the intervals on the full query set given in Tab.~\ref{tab:bootstrap}. The gain of \algname{} is significant over the base model and over all five baselines on both backbones, as every interval excludes zero.

\noindent\textbf{Results.}
On the queries that the base model answers correctly, \algname{} exceeds SFT by 11.3 points on both backbones, with 95\% confidence intervals of $[4.8, 17.5]$ on Qwen3-VL-4B and $[4.5, 18.2]$ on Gemma-4-E4B ($p = 0.0008$ for both). On the second set, the gap is 6.8 points on Qwen3-VL-4B ($[1.4, 12.2]$, $p = 0.016$) and 6.7 points on Gemma-4-E4B ($[1.6, 12.0]$, $p = 0.008$). The conclusion of Tab.~\ref{tab:fixed_set} does not depend on how the queries are chosen.

\subsection{Details of the Reward Components}
\label{app:reward_ablation}

\noindent\textbf{Settings.} For the judge-based signals, the judge is given the answer candidate together with frames sampled from the evidence intervals and returns a support score, using Qwen3.6-35B-A3B as the external judge and the frozen Qwen3-VL-4B-Instruct as the self-judge. For Ext. LLM Score Only, the external judge is given the same frames together with the candidate and returns a single overall score, which is used alone as the reward. The grounding-only run tests whether $S_i$ carries a learning signal on its own. As $S_i$ is then the only term, $\lambda$ no longer balances two terms and only sets the scale of the advantage, so we use $\lambda = 8$ to bring it to the scale of \algname{}.

\noindent\textbf{Significance.}
Under the query-level paired bootstrap of Sec.~\ref{app:fixed_set}, the gain of \algname{} over correctness alone is 4.6 points in \textit{All} (95\% CI $[1.3, 8.0]$, $p = 0.004$) and 5.0 points in \textit{Noisy} ($[1.4, 8.7]$, $p = 0.006$). By comparison, the judge-based signals of Tab.~\ref{tab:grounding_signals} add less than $0.5$ points over correctness alone in \textit{Noisy}.

\noindent\textbf{Grounding analysis.}
We apply the grounding analysis of Fig.~\ref{fig:gen_attention} to the model trained with correctness alone, on Qwen3-VL-4B. Correctness alone raises the hit rate of the base model from 12.9\% to 23.9\% and the accuracy among the hits from 46.0\% to 50.2\%. Adding $S_i$ raises them further, to 33.3\% and 54.3\%. The grounding term thus leads the generator to attend to the evidence more often and to answer more accurately when it attends to the evidence.

\needspace{13\baselineskip}
\subsection{Effect of $\lambda$}
\label{app:lambda}

\noindent

\begin{wrapfigure}{r}{0.45\textwidth}
\vspace*{-0.4cm}
  \centering
  \includegraphics[width=1.0\linewidth]{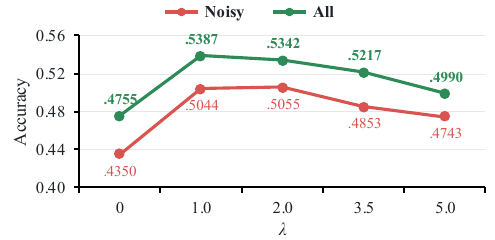}
  \caption{Effect of $\lambda$ on V-RAGBench.}
  \label{fig:lambda}
\end{wrapfigure}
Fig.~\ref{fig:lambda} varies the weight $\lambda$ of the grounding score with all other settings fixed. For every $\lambda$ that we test, \algname{} improves over correctness alone ($\lambda = 0$) in both \textit{Noisy} and \textit{All}, so the gain from the grounding score does not depend on a particular weight. Accuracy peaks at a moderate weight and declines as $\lambda$ grows, since the grounding score carries no direct signal for answer correctness and a large weight lets it dominate the correctness score. This is consistent with the lower accuracy of the grounding score alone in Tab.~\ref{tab:ablation_reward}. We fixed $\lambda = 3.5$ before this analysis and used it in all experiments without tuning it on the test queries. Across all tested weights, \algname{} outperforms every baseline in Tab.~\ref{tab:main_results}.

\subsection{Token Compression}
\label{app:compression}

Tab.~\ref{tab:compression_full} shows the results of the Qwen3-VL-4B base model and \algname{} with two token compression methods, in addition to the frame selection results in Tab.~\ref{tab:compression}.

\noindent\textbf{Methods.}
FastV~\cite{chen2024image} drops the visual tokens that receive the least attention from the other tokens at an early layer of the language model. HiPrune~\cite{liu2026hiprune} keeps the tokens with the highest attention in a middle layer of the vision encoder, which cover object regions, and in its output layer, which carry the global context.

\needspace{13\baselineskip}
\begin{wraptable}{r}{0.5\textwidth}
\vspace*{-0.45cm}
\centering
\caption{Token compression on Qwen3-VL-4B. Token counts are the input length at $k{=}10$.}
\label{tab:compression_full}
\scriptsize
\setlength{\tabcolsep}{2.5pt}
\begin{tabular}{@{}l cccc cc@{}}
\toprule
\textbf{Method} & \textit{Ideal} & $k{=}3$ & $k{=}5$ & $k{=}10$ & \textbf{Noisy} & \textbf{All} \\
\midrule
\multicolumn{7}{@{}l}{\textit{No compression (90.3K tokens)}} \\
Base Model & 0.5178 & 0.4145 & 0.3500 & 0.3178 & 0.3592 & 0.3997 \\
+ \algname{} & \textbf{0.6278} & \textbf{0.5115} & \textbf{0.4900} & \textbf{0.4567} & \textbf{0.4853} & \textbf{0.5217} \\
\midrule
\multicolumn{7}{@{}l}{\textit{FastV (47.9K tokens, 53\%)}} \\
Base Model & 0.4778 & 0.3867 & 0.3600 & 0.3033 & 0.3490 & 0.3818 \\
+ \algname{} & \textbf{0.5978} & \textbf{0.4885} & \textbf{0.4889} & \textbf{0.4244} & \textbf{0.4667} & \textbf{0.5001} \\
\midrule
\multicolumn{7}{@{}l}{\textit{HiPrune (33.8K tokens, 37\%)}} \\
Base Model & 0.4578 & 0.4012 & 0.3356 & 0.3178 & 0.3501 & 0.3776 \\
+ \algname{} & \textbf{0.5978} & \textbf{0.5115} & \textbf{0.4789} & \textbf{0.4533} & \textbf{0.4804} & \textbf{0.5104} \\
\bottomrule
\end{tabular}
\end{wraptable}
\textbf{Results.}
\algname{} keeps its advantage over the base model when the visual tokens are compressed. With FastV, which keeps 53\% of the tokens, \algname{} is 11.8 points above the base model in \textit{Noisy Avg.}, and with HiPrune, which keeps 37\%, it is 13.0 points above. These gains are close to the 12.6 points obtained without compression. Compression also costs \algname{} little accuracy. With HiPrune, its \textit{Noisy Avg.} drops by only 0.5 points, from 0.4853 to 0.4804, while the input shrinks to about a third. Compression alone, however, does not address the difficulty of the Video-RAG setup. Both methods are designed to remove redundant tokens rather than to tell the evidence apart from distractors, and the \textit{Noisy Avg.} of the base model stays at 0.3490 with FastV and 0.3501 with HiPrune, slightly below the 0.3592 without compression.

\subsection{Longer Supervised Training}
\label{app:sft_epochs}

\begin{table}[ht]
\centering
\caption{Supervised baselines trained for twice as many steps.}
\label{tab:sft_2ep}
\footnotesize
\setlength{\tabcolsep}{3.4pt}
\resizebox{\textwidth}{!}{%
\begin{tabular}{@{}l cccccc c cccccc@{}}
\toprule
\multirow{2.5}{*}{\textbf{Method}} & \multicolumn{6}{c}{\textbf{V-RAGBench}} & & \multicolumn{6}{c}{\textbf{CG-Bench}} \\
\cmidrule(lr){2-7} \cmidrule(lr){9-14}
 & \textit{Ideal} & $k{=}3$ & $k{=}5$ & $k{=}10$ & \textbf{Noisy} & \textbf{All} & & \textit{Ideal} & $k{=}3$ & $k{=}5$ & $k{=}10$ & \textbf{Noisy} & \textbf{All} \\
\midrule
\multicolumn{14}{@{}l}{\textit{\textbf{Qwen3-VL-4B-Instruct}}} \\
+ SFT & 0.5444 & 0.4485 & 0.4278 & 0.4111 & 0.4286 & 0.4582 & & 0.4593 & 0.3220 & 0.3397 & 0.3280 & 0.3299 & 0.3623 \\
+ RAFT & 0.4956 & 0.4339 & 0.3944 & 0.3756 & 0.4004 & 0.4247 & & 0.4487 & 0.3228 & 0.3323 & 0.3302 & 0.3284 & 0.3585 \\
+ RetROBUST & 0.4944 & 0.4448 & 0.4178 & 0.3811 & 0.4137 & 0.4343 & & 0.4339 & 0.3164 & 0.3228 & 0.3312 & 0.3235 & 0.3511 \\
+ Implicit SFT & 0.5011 & 0.4448 & 0.4100 & 0.3900 & 0.4141 & 0.4363 & & 0.4413 & 0.3259 & 0.3323 & 0.3407 & 0.3330 & 0.3601 \\
\rowcolor{gray!15}
+ \algname{} (Ours) & \textbf{0.6278} & \textbf{0.5115} & \textbf{0.4900} & \textbf{0.4567} & \textbf{0.4853} & \textbf{0.5217} & & \textbf{0.5397} & \textbf{0.3725} & \textbf{0.3704} & \textbf{0.3725} & \textbf{0.3718} & \textbf{0.4138} \\
\midrule
\multicolumn{14}{@{}l}{\textit{\textbf{Gemma-4-E4B-it}}} \\
+ SFT & 0.4667 & 0.4145 & 0.3833 & 0.3367 & 0.3771 & 0.4000 & & 0.3831 & 0.2720 & 0.2857 & 0.2921 & 0.2832 & 0.3082 \\
+ RAFT & 0.4222 & 0.3782 & 0.3433 & 0.3256 & 0.3482 & 0.3671 & & 0.3619 & 0.2783 & 0.2772 & 0.2603 & 0.2720 & 0.2944 \\
+ RetROBUST & 0.4211 & 0.3782 & 0.3322 & 0.3189 & 0.3421 & 0.3623 & & 0.3460 & 0.2656 & 0.2688 & 0.2688 & 0.2677 & 0.2873 \\
+ Implicit SFT & 0.4256 & 0.3976 & 0.3533 & 0.3456 & 0.3646 & 0.3801 & & 0.3704 & 0.2688 & 0.2910 & 0.2624 & 0.2741 & 0.2981 \\
\rowcolor{gray!15}
+ \algname{} (Ours) & \textbf{0.5067} & \textbf{0.4812} & \textbf{0.4344} & \textbf{0.4256} & \textbf{0.4461} & \textbf{0.4616} & & \textbf{0.4254} & \textbf{0.3577} & \textbf{0.3365} & \textbf{0.3577} & \textbf{0.3506} & \textbf{0.3693} \\
\bottomrule
\end{tabular}%
}
\end{table}

To compare under a setting that favors the supervised baselines, Tab.~\ref{tab:sft_2ep} extends the baselines' training from 112 to 224 optimizer steps. Even so, \algname{} remains the best method in every setting on both backbones. The additional training helps the baselines mainly on V-RAGBench, where the best one, SFT, reaches 0.4286 in \textit{Noisy} on Qwen3-VL-4B, still 5.7 points below \algname{}. On CG-Bench, it changes their \textit{All} accuracy by at most 1.1 points. Longer supervised training therefore does not carry over to the out-of-distribution benchmark.

\needspace{16\baselineskip}
\subsection{V-RAGBench with End-to-End Retrieval}
\label{app:e2e_retrieval}

\begin{wraptable}{r}{0.47\textwidth}
\vspace*{-0.45cm}
\centering
\caption{V-RAGBench with end-to-end retrieval. The input is the top-$k$ chunks of Qwen3-VL-Embedding-8B, without guaranteed evidence.}
\label{tab:rr_vrag}
\scriptsize
\setlength{\tabcolsep}{7pt}
\begin{tabular}{@{}l cc@{}}
\toprule
\textbf{Method} & Qwen3-VL-4B & Gemma-4-E4B \\
\midrule
Base Model & 0.307 & 0.301 \\
+ SFT & 0.317 & 0.311 \\
+ RAFT & 0.310 & 0.306 \\
+ ReOrdering & 0.313 & 0.301 \\
+ RetROBUST & 0.339 & 0.291 \\
+ Implicit SFT & 0.335 & 0.311 \\
\rowcolor{gray!15}
+ \algname{} (Ours) & \textbf{0.412} & \textbf{0.404} \\
\bottomrule
\end{tabular}
\end{wraptable}
\textbf{End-to-end retrieval.}
The main experiments on V-RAGBench always include the evidence in the input. Tab.~\ref{tab:rr_vrag} repeats them with end-to-end retrieval, where the input is the top-$k$ chunks returned by Qwen3-VL-Embedding-8B. We report the accuracy averaged over $k \in \{3, 5, 10\}$ and three runs. Although the evidence is not guaranteed to be present, \algname{} raises the accuracy of Qwen3-VL-4B from 0.307 to 0.412 and that of Gemma-4-E4B from 0.301 to 0.404, whereas no baseline improves either backbone by more than 3.2 points. On Qwen3-VL-4B, the gain over the best baseline, RetROBUST, is 7.3 points (95\% CI $[3.0, 11.6]$).

\begin{wraptable}{r}{0.47\textwidth}
\vspace*{-0.45cm}
\centering
\caption{Effect of the retriever on V-RAGBench with end-to-end retrieval.}
\label{tab:rr_retriever}
\scriptsize
\setlength{\tabcolsep}{7pt}
\begin{tabular}{@{}l cc@{}}
\toprule
\textbf{Method} & 8B retriever & 2B retriever \\
\midrule
Base Model & 0.307 & 0.299 \\
+ SFT & 0.317 & 0.307 \\
+ RAFT & 0.310 & 0.297 \\
+ ReOrdering & 0.313 & 0.295 \\
+ RetROBUST & 0.339 & 0.321 \\
+ Implicit SFT & 0.335 & 0.305 \\
\rowcolor{gray!15}
+ \algname{} (Ours) & \textbf{0.412} & \textbf{0.386} \\
\bottomrule
\end{tabular}
\end{wraptable}
\textbf{Dependence on the retriever.} To analyze whether the gain is tied to the retriever used to build the training inputs, Tab.~\ref{tab:rr_retriever} replaces the 8B retriever with Qwen3-VL-Embedding-2B at inference, using Qwen3-VL-4B as the generator and the same averaging. The gain of \algname{} over the base model is still 8.7 points (95\% CI $[4.6, 12.9]$), and its gain over the best baseline is 6.5 points. The benefit of calibrating the generator is therefore not specific to the retriever seen during training.

\subsection{Smaller Backbone}
\label{app:2b}

\begin{table}[h!]
\centering
\caption{\algname{} with Gemma-4-E2B on V-RAGBench.}
\label{tab:2b}
\footnotesize
\setlength{\tabcolsep}{8pt}
\begin{tabular}{@{}l ccc@{}}
\toprule
\textbf{Method} & \textit{Ideal} & \textbf{Noisy} & \textbf{All} \\
\midrule
Base Model & 0.2433 & 0.2255 & 0.2301 \\
+ SFT & 0.3589 & 0.2922 & 0.3092 \\
+ \algname{} (Ours) & \textbf{0.4322} & \textbf{0.3406} & \textbf{0.3640} \\
\bottomrule
\end{tabular}
\end{table}

Tab.~\ref{tab:2b} also evaluates \algname{} on a smaller backbone, Gemma-4-E2B. \algname{} improves the \textit{Noisy} accuracy of the base model by 11.5 points and remains 4.8 points above SFT. This shows that \algname{} is not limited to 4B-scale models and also applies to a backbone of a different scale.

\subsection{Additional Qualitative Example}
\label{app:qualitative}

\begin{figure}[t]
    \centering
    \includegraphics[width=\textwidth]{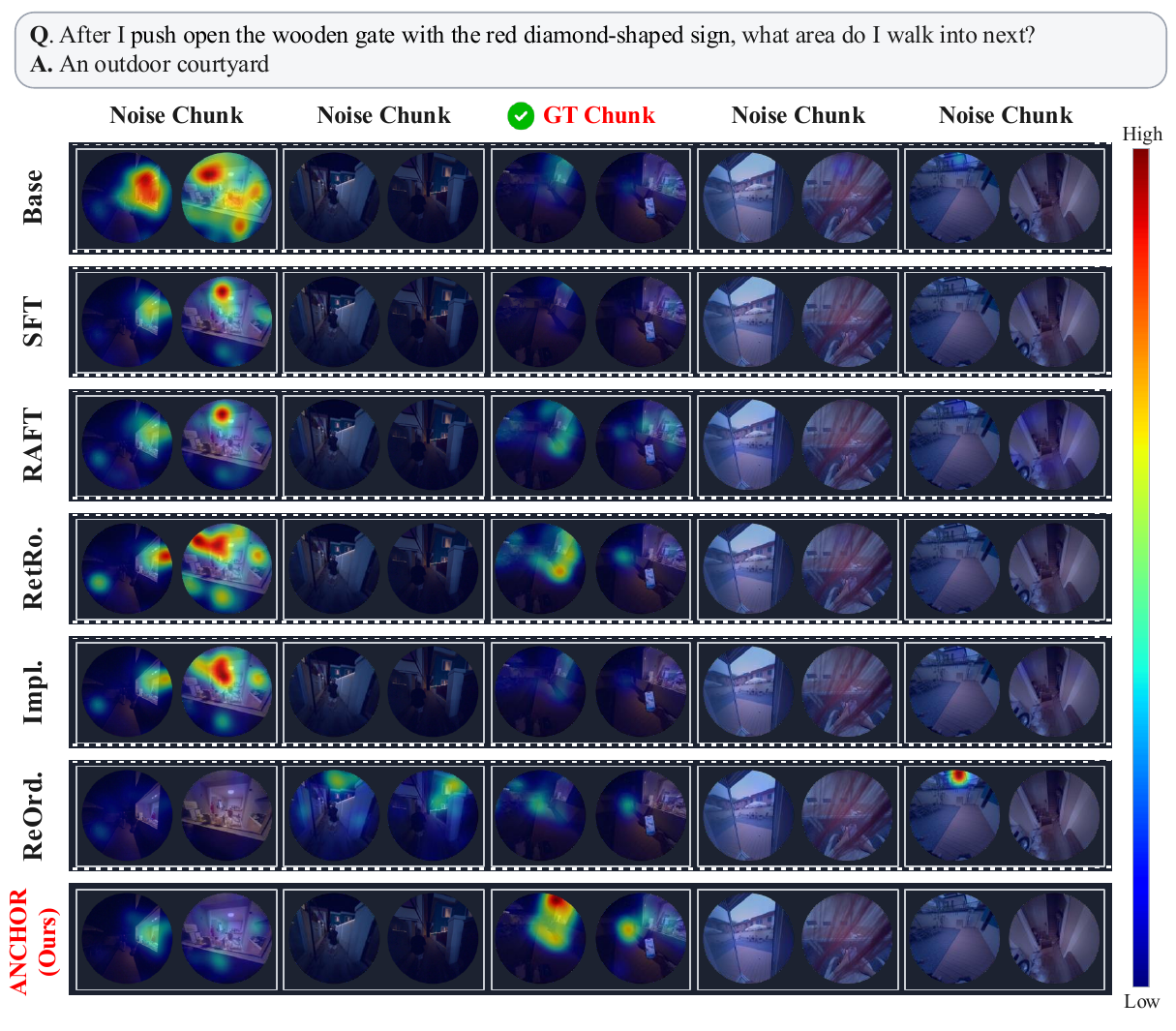}
    \caption{Qualitative example of the visual attention of all methods.}
    \label{fig:supp_att}
\end{figure}

Fig.~\ref{fig:supp_att} shows the visual attention of all methods for the example in Fig.~\ref{fig:teaser}(b). \algname{} places its strongest attention on the ground-truth chunk, whereas most baselines focus on a distractor chunk.

\end{document}